\documentclass[10pt,twocolumn,letterpaper]{article}

\usepackage[pagenumbers]{cvpr}

\usepackage{colortbl}
\usepackage{multirow}
\usepackage{tikz}
\definecolor{cogblue}{HTML}{2E6BAD}
\definecolor{execorange}{HTML}{D67820}
\definecolor{evoteal}{HTML}{168C7C}

\newcommand{\method}{e\textsuperscript{2}RUA}
\newif\ifabstractmarkup
\abstractmarkupfalse
\definecolor{absContext}{HTML}{1F5AA6}
\definecolor{absMotivation}{HTML}{9A6700}
\definecolor{absBenchmark}{HTML}{007F73}
\definecolor{absFinding}{HTML}{7A3E9D}
\definecolor{absEvaluator}{HTML}{B45220}
\definecolor{absEvolution}{HTML}{A43768}
\definecolor{absMeaning}{HTML}{485569}
\newcommand{\absunit}[3]{%
  \ifabstractmarkup{\color{#1}\mbox{\textbf{[#2]}} #3}\else #3\fi}

\usepackage{tabularx,array,supertabular}
\usetikzlibrary{arrows.meta,positioning,fit,backgrounds,calc,shapes.misc,decorations.pathreplacing}
\usepackage[skins,breakable]{tcolorbox}
\usepackage{makecell,pifont,placeins}
\usepackage{microtype}
\definecolor{ink}{HTML}{1E2430}
\definecolor{muted}{HTML}{7C828C}
\definecolor{cogblue}{HTML}{2E6BAD}
\definecolor{execorange}{HTML}{D67820}
\definecolor{evoteal}{HTML}{168C7C}
\definecolor{sempurple}{HTML}{7D5BA6}
\definecolor{spaorange}{HTML}{D9773A}
\definecolor{badred}{HTML}{B8452F}
\definecolor{goodgreen}{HTML}{2E7D5B}
\definecolor{panel}{HTML}{F4F5F7}
\definecolor{rule}{HTML}{C9CDD3}
\definecolor{solc}{HTML}{2B2F36}
\definecolor{dsc}{HTML}{4D6BFE}
\definecolor{mmc}{HTML}{E0457B}
\definecolor{glmc}{HTML}{2A9D8F}
\definecolor{lunac}{HTML}{8A8F98}
\definecolor{navy}{HTML}{1F3A68}
\definecolor{pBlue}{HTML}{EAF1F9}\definecolor{pBlueD}{HTML}{9AB3CB}
\definecolor{pPink}{HTML}{FBE6E7}\definecolor{pPinkD}{HTML}{CB9A9D}
\definecolor{pGreen}{HTML}{EEF6EA}\definecolor{pGreenD}{HTML}{ABCB9A}
\definecolor{pYellow}{HTML}{FEF8DC}\definecolor{pYellowD}{HTML}{CBC49A}
\definecolor{pPurple}{HTML}{F4EFFA}\definecolor{pPurpleD}{HTML}{B49ACB}
\definecolor{pCream}{HTML}{FCF3EC}\definecolor{pCreamD}{HTML}{DDC7B0}
\definecolor{pGray}{HTML}{F4F5F7}\definecolor{pGrayD}{HTML}{C9CDD3}
\definecolor{aBlue}{HTML}{2F5E9E}\definecolor{aGreen}{HTML}{4E8A3E}\definecolor{aPurple}{HTML}{7D5BA6}
\definecolor{aOrange}{HTML}{D9773A}\definecolor{aRed}{HTML}{B03A3A}

\tikzset{
  panel/.style={draw=#1D, fill=#1, rounded corners=5pt, line width=0.7pt},
  card/.style={draw=#1D, fill=white, rounded corners=3pt, line width=0.55pt},
  ptitle/.style={font=\small\bfseries, text=navy, inner sep=0pt},
  chipw/.style={draw=#1D, fill=white, rounded corners=4pt, inner sep=1.8pt, font=\scriptsize, text=black!85},
}

\newcommand{\cmark}{\textcolor{goodgreen}{\ding{51}}}
\newcommand{\xmark}{\textcolor{badred}{\ding{55}}}
\newcommand{\code}[1]{\texttt{#1}}
\newcommand{\newtask}[1]{\textcolor{navy}{\textbf{#1}}}
\newcommand{\sref}[1]{\S\ref{#1}}

\newtcolorbox{promptbox}[1]{enhanced,breakable,colback=panel,colframe=rule,boxrule=0.4pt,arc=1.5pt,
  left=4pt,right=4pt,top=3pt,bottom=3pt,fonttitle=\footnotesize\bfseries,coltitle=navy,
  colbacktitle=white,title={#1},attach boxed title to top left={xshift=4pt,yshift=-5pt},
  boxed title style={boxrule=0pt,colframe=white,arc=1pt,left=2pt,right=2pt,top=0pt,bottom=0pt},fontupper=\scriptsize}

\definecolor{cvprblue}{rgb}{0.21,0.49,0.74}
\usepackage[pagebackref,breaklinks,colorlinks,allcolors=cvprblue]{hyperref}

\makeatletter
\patchcmd{\NAT@citexnum}
  {\NAT@parse{\@citeb}}
  {\NAT@parse{\@citeb}\Hy@backout{\@citeb\@extra@b@citeb}}
  {}{\PackageError{e2RUA}{Failed to patch citation back-references}{Check the natbib and hyperref versions.}}
\makeatother

\title{\method: Evaluating and Evolving Vision-Language Robot-Use Agents}

\newcommand{\eTwoRUAWebpageURL}{https://bbbbhua1.github.io/e2RUA-page/}
\newcommand{\eTwoRUACodeURL}{https://github.com/roboquiz/roboquiz}
\author{\begin{minipage}{0.97\textwidth}
\centering\fontsize{10}{12}\selectfont
Bohua Zhang$^{1,2,5,*}$\quad Weimin Ouyang$^{1,5,*}$\quad Yi Zhang$^{5,*}$\quad Xiaobao Wei$^{1,5}$\quad Jiajun Cao$^{1,5}$\\[0pt]
Kai Tang$^{1,5}$\quad Jixian Wu$^{1,5}$\quad Jing Xie$^{2}$\quad Ziyi Wang$^{2,5}$\quad Zhimo Song$^{2,5}$\\[0pt]
Tinghao Wang$^{1,5}$\quad Zhiyuan Qin$^{5}$\quad Yong Dai$^{5}$\quad Jingming Zhang$^{3}$\quad Shiji Zhou$^{4}$\\[0pt]
Fangyuan Zhao$^{1}$\quad Xiaozhu Ju$^{5}$\quad Jian Tang$^{5,\dagger}$\quad Shanghang Zhang$^{1,\dagger}$\\[2pt]
{\fontsize{9}{11}\selectfont
$^{1}$State Key Laboratory of Multimedia Information Processing,\\
School of Computer Science, Peking University\\
$^{2}$University of Electronic Science and Technology of China\\
$^{3}$Carnegie Mellon University\quad $^{4}$Beihang University\\
$^{5}$Beijing Innovation Center of Humanoid Robotics\\[3pt]
$^{*}$Equal contribution.\qquad $^{\dagger}$Corresponding authors.\\[2pt]
\textbf{Webpage:} \expandafter\url\expandafter{\eTwoRUAWebpageURL}\\
\textbf{Code:} \expandafter\url\expandafter{\eTwoRUACodeURL}}
\end{minipage}}

\newcommand{\archfigure}[3]{
  \IfFileExists{figures/#1.pdf}{\includegraphics[width=\textwidth]{figures/#1.pdf}}{%
  \IfFileExists{figures/#1.png}{\includegraphics[width=\textwidth]{figures/#1.png}}{%
  \fbox{\parbox[c][#2][c]{0.98\textwidth}{\centering\large #3}}}}}

\hypersetup{
  pdftitle={e2RUA: Evaluating and Evolving Vision-Language Robot-Use Agents},
  pdfauthor={Bohua Zhang, Weimin Ouyang, Yi Zhang, Xiaobao Wei, Jiajun Cao, Kai Tang, Jixian Wu, Jing Xie, Ziyi Wang, Zhimo Song, Tinghao Wang, Zhiyuan Qin, Yong Dai, Jingming Zhang, Shiji Zhou, Fangyuan Zhao, Xiaozhu Ju, Jian Tang, Shanghang Zhang}
}
\begin{document}
\makeatletter
\patchcmd{\@maketitle}{\vskip .375in}{\vskip .08in}{}{}
\patchcmd{\@maketitle}{\vspace*{24pt}}{\vspace*{4pt}}{}{}
\patchcmd{\@maketitle}{\vspace*{12pt}}{\vspace*{0pt}}{}{}
\patchcmd{\@maketitle}{\vskip .5em}{\vskip 0pt}{}{}
\patchcmd{\abstract}{\vspace*{12pt}}{\vspace*{5pt}}{}{}
\g@addto@macro\@maketitle{%
  \par\noindent
  \begin{minipage}{\textwidth}
\centering
    \includegraphics[width=0.85\textwidth]{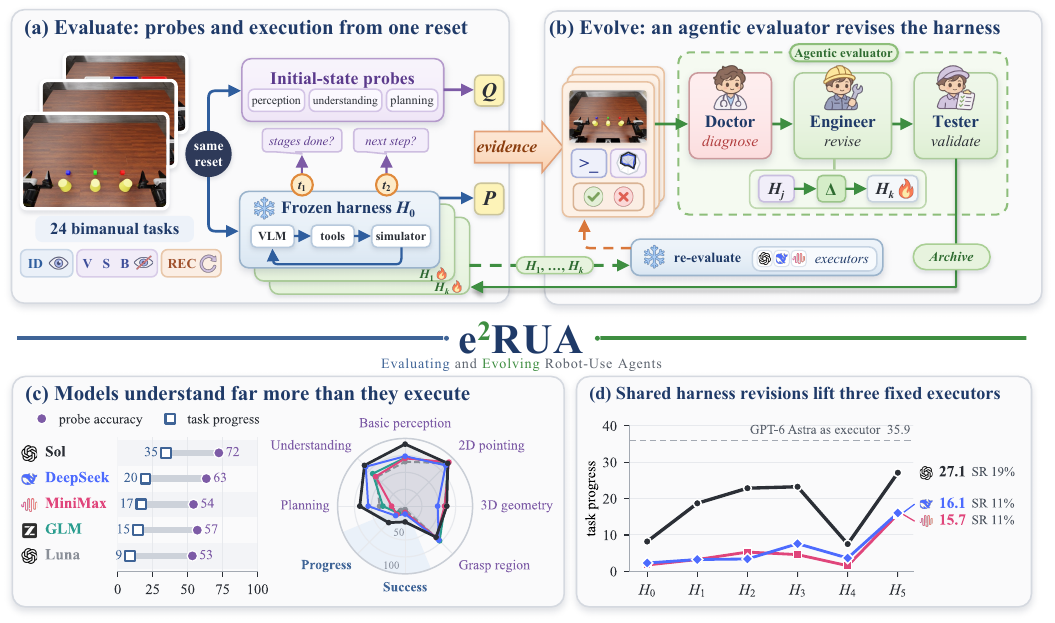}
    \captionof{figure}{\textbf{Overview of \method{}.} (a) Paired capability probes and robot execution. (b) Diagnosis-driven harness revision by an agentic evaluator. (c) Capability and execution profiles across VLMs. (d) Performance across shared harness revisions with three fixed executors.}
    \label{fig:teaser}
  \end{minipage}
  \par\vspace{0.5em}
}
\makeatother
\maketitle
\begin{abstract}
\setlength{\emergencystretch}{2em}
\absunit{absContext}{Context}{Vision-language models (VLMs) increasingly serve as the decision-making core of robot agents,}
\absunit{absMotivation}{Motivation}{yet current evaluations often assess visual question answering in isolation or summarize perception, reasoning, and control through end-to-end task success.}
\absunit{absBenchmark}{Benchmark}{We introduce \textbf{\method{}}, a benchmark and agentic evaluation framework for measuring and improving VLM-driven robot control. \method{} covers 24 bimanual manipulation tasks under in-distribution, visual, semantic, and behavioral shifts, and failure recovery. A unified protocol interleaves task-aligned visual questions with online execution and combines capability scores with environment-grounded task progress. This assesses perception, task understanding, planning, state tracking, and action execution within the same episodes.}
\absunit{absFinding}{Finding 1}{Evaluations of five VLMs show that models understand far more than they execute: episodes with fully correct basic-perception, understanding, and planning answers still fail, and accurate 2D pointing does not yield grasp-usable 3D localization.}
\absunit{absEvaluator}{Evaluator}{An agentic evaluator then closes the loop by revising the execution harness from capability profiles and execution traces, with the executors and protocol fixed.}
\absunit{absEvolution}{Finding 2}{Five rounds raise three executors' task progress by 13.8--18.9 points and success rates from 0\% to 11--19\%. The final harness improves progress and success rates on tasks excluded from refinement.}
\end{abstract}

\section{Introduction}
\label{sec:intro}

Vision-language models (VLMs) increasingly serve as decision makers in robot agents that interpret visual observations and direct actions through tool interfaces without task-specific training~\cite{liang2022cap,chu2026openrua,hu2026via,jia2026agentpolicy}. In this role, a model must identify relevant objects, understand goals and constraints, ground actions in physical space, and update its decisions as the scene changes, including under unfamiliar appearances, alternative instructions, and failed actions. These demands call for evaluating the full decision process rather than only whether an agent succeeds.

Existing evaluations offer complementary but incomplete views of this process. Embodied visual question answering benchmarks assess perception, reasoning, and planning from images or recorded observations~\cite{sermanet2023robovqa,luo2025robobench,qi2025bear}, whereas interactive benchmarks assess task progress and success of complete robot agents~\cite{yang2025embodiedbench,fu2026capx,chen2026robodojo}. Questions evaluated separately from action do not directly expose how a model interprets states produced by its own behavior, while aggregate outcomes obscure which judgments preceded a failure. For example, a failed placement may result from choosing the wrong target, misjudging a grasp position, or continuing under the mistaken belief that an object is held. Distinguishing these situations requires task-aligned measurements of capability and execution within the same episodes.

To meet this need, we introduce \method{} (Evaluating and Evolving Robot-Use Agents), a benchmark and agentic evaluation framework for VLM-driven robot control (Fig.~\ref{fig:teaser}). The benchmark comprises 24 bimanual manipulation tasks in RoboDojo~\cite{chen2026robodojo}, with 391 cases per model spanning in-distribution evaluation, visual, semantic, and behavioral shifts, and failure recovery. A unified protocol interleaves task-aligned questions on perception, task understanding, planning, and state tracking with online execution, and pairs these judgments with environment-grounded task progress and success. All models act through a common, fixed harness whose geometric tools compute but leave object selection and action decisions to the VLM. This design supports controlled comparisons of capability and execution under distribution shifts and after failures.

Evaluating five VLMs, we observe a persistent gap between accurate 2D pointing and grasp-usable 3D localization, while perception, task understanding, and planning are associated with execution progress. To turn these diagnostics into improvements, we develop an agentic evaluator that analyzes capability profiles and execution traces and revises the prompts, tools, feedback, and memory of the execution harness while executor models and the evaluation protocol remain fixed. The evaluator works between episodes and tests each revision through robot execution. Across three executor models, five revision rounds increase task progress by 13.8--18.9 points and raise success rates from 0\% to 11--19\%. The final harness also improves progress and success for all three models on five tasks excluded from refinement.

Our contributions are threefold:
\begin{itemize}
    \item \textbf{Benchmark.} We introduce \method{}, which pairs task-aligned capability questions with closed-loop execution across 24 bimanual tasks, distribution shifts, and failure recovery.
    \item \textbf{Diagnosis.} We study five VLMs in detail, revealing gaps between visual grounding and manipulation requirements and how perception, understanding, and planning relate to execution.
    \item \textbf{Agentic evaluator.} We develop an evaluator that revises the harness from capability profiles and execution evidence, improving progress and success for three fixed executors.
\end{itemize}

\section{Related Work}
\label{sec:related}

\textbf{VLM robot control and embodied capability evaluation.} Robot-use agents build on language-model programs over perception and control primitives~\cite{liang2022cap} and now manipulate through minimal or visual tool interfaces without task-specific training~\cite{chu2026openrua,hu2026via,jia2026agentpolicy}. Evaluation has developed along two complementary directions. Robotics-focused VQA benchmarks, including RoboVQA, RoboBench, and BEAR, measure perception, task understanding, and reasoning through images or recorded observations~\cite{sermanet2023robovqa,luo2025robobench,qi2025bear}. Interactive benchmarks such as EmbodiedBench, CaP-X, and RoboDojo evaluate execution through task progress, success, and capability-oriented task settings~\cite{yang2025embodiedbench,fu2026capx,chen2026robodojo}. These approaches provide detailed cognitive measurements or behavior-based assessments, but their scores do not by themselves show how an agent's judgments relate to the states and outcomes of its own execution. \method{} connects the two by interleaving task-aligned capability questions with closed-loop robot control and pairing the answers with environment-grounded progress within the same episodes.

\textbf{Feedback-guided system improvement.} For general-purpose agents, execution feedback supports automated revision of agent programs and workflows~\cite{hu2024adas} and reflective optimization of prompts~\cite{agrawal2025gepa}. Meta-Harness extends this approach to harness code, using the code, scores, and traces of previous candidates to guide subsequent revisions~\cite{lee2026metaharness}. Recursive self-improvement (RSI) for robot control is an emerging direction. Recent systems refine policies, policy code, and reusable skills through interaction~\cite{tang2026safedojo,elmaaroufi2026rho,lu2026aspire}, or use execution evidence to revise control strategies, memory, and harness configurations under fixed model weights~\cite{yu2026robodoctor,wang2026regenharness}. \method{} contributes a benchmark-informed approach to this line of work. Our agentic evaluator combines capability profiles with execution traces to diagnose bottlenecks and revise the harness. Each revision is tested through robot execution while executor models and the evaluation protocol remain fixed.

\section{Benchmark Design}
\label{sec:benchmark}

\begin{figure*}[t]
    \centering
    \includegraphics[width=\textwidth]{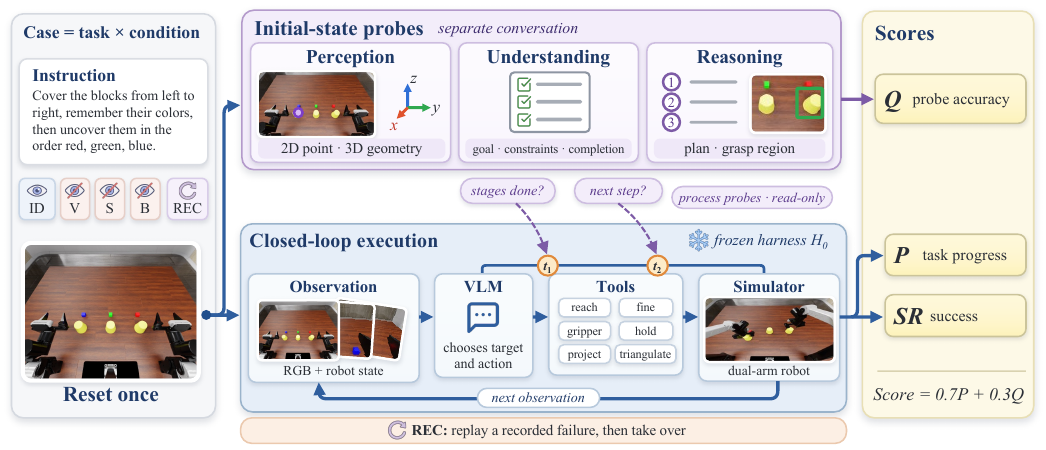}
    \caption{\textbf{Benchmark protocol.} Left: task instructions and evaluation conditions. Upper middle: initial-state capability probes. Lower middle: closed-loop execution with process probes. Right: probe accuracy, task progress, and success. Bottom strip: failure-recovery evaluation.}
    \label{fig:benchmark-protocol}
\end{figure*}

\method{} pairs capability assessment with robot execution in the same manipulation episodes.
Given a task instruction and an initialized scene, the benchmark measures the judgments needed to complete the task alongside environment-grounded progress and success.
Figure~\ref{fig:benchmark-protocol} outlines how task-aligned questions, a shared control interface, and condition-specific protocols produce these paired measurements.

\subsection{Tasks and Evaluation Conditions}
\label{sec:benchmark-tasks}

The task suite covers both physical manipulation and the decisions that organize it.
We use the Isaac Sim simulator with a dual-arm ARX~X5 robot.
The suite comprises 24 tasks: 17 inherited from RoboDojo~\cite{chen2026robodojo} and seven introduced in this work.
The inherited tasks cover pick-and-place, stacking, insertion, deformable objects, and tool use.
The seven new tasks require categorical and spatial reasoning, ordered or timed interactions, and state-dependent goals.
For example, clearing a keyboard before closing a laptop imposes a prerequisite, holding a button until a visual cue requires deciding when to release, and mirroring a layout requires reasoning about relative positions.

Each \emph{case} specifies a task, an evaluation condition, and a concrete layout or variant; an \emph{episode} is one model's execution of that case.
The suite contains 391 cases per model (Table~\ref{tab:benchmark-conditions}).
The in-distribution condition (ID) provides five reference layouts per task.
Visual (V), semantic (S), and behavioral (B) shifts change appearance, instruction wording, or interaction requirements relative to the reference configurations.
Semantic variants preserve the task goals and constraints, while behavioral variants change requirements such as action order, object composition, mass, or friction.
Failure recovery (REC) measures control from a failed state through replay and takeover.
Full task descriptions and OOD variants are provided in the supplementary material.

\begin{table}[t]
\centering\small
\setlength{\tabcolsep}{4pt}
\caption{\textbf{Evaluation conditions and case counts.} Initial probes accompany execution in ID/V/S/B; process probes are added in ID. REC measures execution only.}
\label{tab:benchmark-conditions}
\begin{tabular}{@{}l r >{\raggedright\arraybackslash}p{0.65\columnwidth}@{}}
\toprule
Condition & Cases & Setting \\
\midrule
ID & 120 & Reference layouts and instructions \\
V & 72 & Camera, illumination, or appearance shifts \\
S & 72 & Alternative wording of goals and constraints \\
B & 63 & Changed interaction requirements or physics \\
REC & 64 & Control after a recorded failure \\
\midrule
Total & 391 & 24 bimanual manipulation tasks \\
\bottomrule
\end{tabular}
\end{table}

\subsection{Task-Aligned Cognitive Probes}
\label{sec:benchmark-probes}

The probes separate judgments that contribute to a successful manipulation episode (Table~\ref{tab:probe-design}).
Six initial-state dimensions assess basic perception, 3D geometry, 2D pointing, task understanding, planning, and grasp/place grounding.
Two process dimensions assess which task stages are complete and which action is admissible next~\cite{cao2026law}.
Initial probes characterize the model before it acts; process probes assess its interpretation of states reached through its own actions.

Different questions about the same scene distinguish recognizing the situation from interpreting the goal and organizing actions.
In a \emph{cover blocks} case, the blocks appear blue, green, and red from left to right, while the instruction requires uncovering red, green, and blue.
Perception asks for the visible color order; task understanding maps the requested order to right, middle, left; planning specifies the covering and uncovering sequence.
During execution, process questions test which stages have been completed and what can be done next.

Task-specific VQA templates, detailed in the supplementary material, use the instruction and scene reset.
Reference answers use the corresponding object states, geometry, and task rules; process references additionally use the state at the checkpoint.
Checks on visibility, unambiguous object references, and geometric validity determine which questions are applicable.
Public questions specify the observation and answer format, while scoring references are stored separately.
Plans are represented through required actions and precedence constraints, and next-step references admit any action allowed by the current task state.

\begin{table}[t]
\centering\small
\setlength{\tabcolsep}{4pt}
\caption{\textbf{Probes assess distinct judgments needed for control.} Initial probes apply to ID/V/S/B; process probes apply to ID.}
\label{tab:probe-design}
\begin{tabular}{@{}>{\raggedright\arraybackslash}p{0.28\columnwidth}>{\raggedright\arraybackslash}p{0.44\columnwidth}>{\raggedright\arraybackslash}p{0.20\columnwidth}@{}}
\toprule
Capability & Judgment assessed & Timing \\
\midrule
Perception & Basic perception of attributes and relations; 3D geometry; 2D target pointing & Initial state \\
Task understanding & Goals, constraints, and completion conditions & Initial state \\
Planning and manipulation & Complete plan; grasp and placement regions & Initial state \\
Process understanding & Completed stages; admissible next action & ID checkpoints \\
\bottomrule
\end{tabular}
\end{table}

\subsection{Unified Evaluation Protocol}
\label{sec:benchmark-protocol}
\label{sec:benchmark-harness}

For ID/V/S/B, we initialize the scene once and first ask the initial probes.
The controller then begins execution from that scene without another reset, using the task instruction, head and wrist RGB views, measured robot state, and camera calibration.
Probe questions, answers, and scoring references are not added to the controller's context.

The initial benchmark harness is fixed across models.
Four commands expose planned motion to a specified pose (\emph{reach}), bounded local motion (\emph{fine}), gripper control, and holding.
Geometric tools compute projections, back-projections, ray--plane intersections, and triangulations from model-selected pixels and public calibration.
The interface also provides reachability queries and pose previews, while the VLM selects objects, arms, target poses, action order, and gripper timing.
Observations and tool outcomes feed the next decision until termination or exhaustion of the shared request, planning, time, or native control-step budget.
Exact budgets and tool definitions are specified in the experimental setup and supplementary material.

When execution reaches predefined checkpoints in ID, we branch from the controller's current context to ask the process probes.
The branch retains observations and interaction history up to that point, disables tools, and never returns its answers to the controller.
For REC, the model first observes a recorded failed trajectory without controlling the robot, then takes over at a designated state.
The native control-step budget restarts at takeover, and the model receives no failure label or repair instructions.
Replay-fidelity checks establish whether the prescribed takeover state has been reproduced.

\subsection{Metrics and Aggregation}
\label{sec:benchmark-metrics}

We report execution through task progress $P$ and success rate (SR).
Progress uses native stage scores for inherited tasks and predefined milestone credit for new tasks, including task-specific ordering and weights.
A successful episode receives 100; partial progress is capped at 90.
SR averages per-task success rates equally under the environment's success criterion.

Cognitive scores follow fixed, answer-specific rules.
Semantic answers use equivalence rules, plans are checked for required actions and precedence, and spatial answers use coordinate tolerances or admissible manipulation regions.
For example, 3D center estimates use a 2\,cm tolerance; all geometric criteria and their calibration are detailed in the supplementary material.
Completed-stage answers are checked against the reached state, and next-step answers are credited for any admissible action.
Unreached checkpoint slots receive zero, so process scores measure both checkpoint reachability and understanding at reached states.

The perception score averages basic perception, 3D geometry, and pointing.
Reasoning averages planning and manipulation grounding, plus process judgments in ID.
The cognitive score $Q$, reported as VQA, averages perception, task understanding, and reasoning.
For diagnosis, we also report planning (\emph{Plan}) and the mean of the two process judgments (\emph{Process}).
Questions and cases are aggregated within each task before tasks are weighted equally within each condition.

All scores use a 0--100 scale.
For $c\in\mathcal{C}=\{\mathrm{ID},\mathrm{V},\mathrm{S},\mathrm{B}\}$, the condition score is $S_c=0.7P_c+0.3Q_c$; REC reports execution only.
The overall score averages execution over five conditions and cognition over four:
\begin{equation}
S_{\mathrm{overall}} = \frac{0.7}{5}\Big(\sum_{c\in\mathcal{C}}P_c+P_{\mathrm{REC}}\Big)+\frac{0.3}{4}\sum_{c\in\mathcal{C}}Q_c .
\label{eq:overall-score}
\end{equation}
This weighting prioritizes task progress while retaining a separate contribution from cognitive judgments.
Component scores, responses, observations, actions, and termination records are preserved for the diagnostic analysis and agentic evaluator in Sec.~\ref{sec:evaluator}.

\section{Agentic Evaluator}
\label{sec:evaluator}

\begin{figure*}[t]
    \centering
    \includegraphics[width=\textwidth]{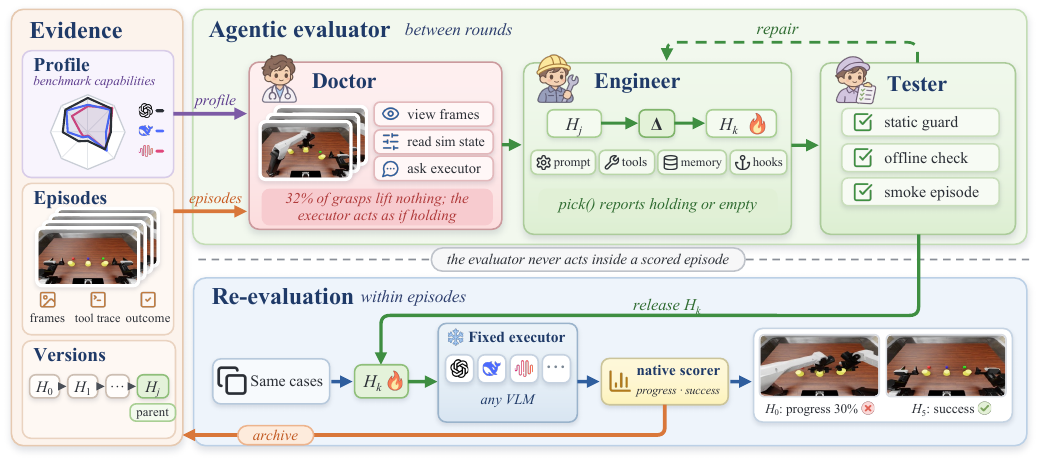}
    \caption{\textbf{Agentic evaluator workflow.} Left: evidence from capability profiles, episodes, and harness versions. Top: Doctor, Engineer, and Tester functions diagnose failures, revise the harness, and validate candidates. Bottom: fixed executors are re-evaluated with the updated harness, and the resulting records return to the archive.}
    \label{fig:agentic-evaluator}
\end{figure*}

The agentic evaluator uses benchmark capability profiles and execution traces to revise the harness through which VLMs control the robot (Fig.~\ref{fig:agentic-evaluator}).
We build the evaluator as a closed loop of diagnosis, revision, validation, evaluation, and archiving, with diagnostic access to visual observations, measured robot states, and action outcomes.
Let $\mathcal F=\{f_m\}_{m=1}^{M}$ denote the fixed executors, $\mathcal B$ their benchmark records, and $\mathcal A_k$ the archive after round $k$.
A coding-agent evaluator combines evidence across these models to produce a shared harness $H_k$, comprising prompts, tools, feedback processing, and episode memory.
The initial archive $\mathcal A_0$ contains the benchmark harness $H_0$ and each executor's baseline traces and scores on a fixed refinement case set.

\subsection{Evidence-Guided Diagnosis}
\label{sec:evaluator-diagnosis}

Diagnosis connects a model's capability profile to the decisions and physical outcomes of individual episodes.
The evaluator reads benchmark records organized by task and condition, including probe questions, answers, and scores.
These records identify judgments that warrant closer inspection, while archived episodes supply the corresponding observations, tool calls, stated action rationales, measured poses, and outcomes.
Together, they support analysis of where recognition, planning, state interpretation, or action execution breaks down.

The evaluator actively investigates candidate explanations.
It can inspect recorded frames and simulator states, or question an executor about selected images using no harness, the baseline harness, an archived version, or a candidate's prompts and tools.
These diagnostic queries probe perception, planning, or next-action judgments without executing the returned actions.
Comparing responses and recorded outcomes helps assess whether a failure involves missing feedback, an unsuitable interface, or a model capability that the harness could support more effectively.
The resulting diagnosis records evidence-supported explanations, their contributing factors, and proposed intervention points.
It links each proposed change to the observations motivating it and the behavior to check after revision.

\subsection{Diagnosis-Guided Harness Revision}
\label{sec:evaluator-revision}

The evaluator translates diagnostic findings into a design note and an executable harness candidate.
The note identifies the bottleneck, proposed change, expected effect, and verification procedure.
A candidate is implemented as a plugin over the fixed runtime: it can revise prompts, tool definitions and implementations, observation and feedback processing, context management, and control routines invoked by the executor.
At round $k$, diagnosis $d_k$ and candidate $\widetilde H_k$ are obtained as
\begin{equation}
\begin{aligned}
d_k &= \operatorname{Diagnose}(\mathcal B,\mathcal A_{k-1}),\\
\widetilde H_k &= \operatorname{Revise}(H_{p_k},d_k),
\end{aligned}
\label{eq:harness-revision}
\end{equation}
where $0\leq p_k<k$ indexes a selected archived parent.
The same candidate addresses evidence gathered across the fixed executors.

The executor models, simulator, execution budgets, termination rules, and scorer remain fixed throughout refinement.
The executor selects targets and invokes tools, which may expand its requests into low-level motion; the evaluator does not act inside scored episodes.
Runtime hooks cannot move the robot; they may veto calls with feedback but cannot insert physical calls or rewrite their arguments.
Recorded simulator truth is available for diagnosis.
The deployed harness uses public observations and measurements, without runtime access to hidden state, scores, or other episodes, and cannot encode scene facts specific to evaluation cases.

\subsection{Validation and Iterative Evaluation}
\label{sec:evaluator-iteration}

Validation checks whether a candidate can run within these boundaries.
Static checks inspect the plugin package, offline checks exercise its interfaces on recorded observations, and a live smoke episode checks integration with the runtime.
Failures return to the evaluator for repair; optional trial episodes support comparisons with the parent before submission.
Passing these checks makes a candidate eligible for formal evaluation, whose outcome determines its performance.

The validated version becomes $H_k$ and is frozen while each executor runs the same case set $\mathcal X$:
\begin{equation}
\begin{aligned}
\mathcal E_{k,m} &= \operatorname{Run}(f_m,H_k,\mathcal X),\\
J_{k,m} &= \frac{1}{|\mathcal X|}\sum_{x\in\mathcal X}P(\tau_{k,m,x}),\\
\mathcal A_k &= \mathcal A_{k-1}\cup\{\mathcal R_k\}.
\end{aligned}
\label{eq:harness-evaluation}
\end{equation}
Here $\mathcal E_{k,m}$ contains the trajectories $\tau_{k,m,x}$ and their observations and tool traces; $P$ is task progress defined in Sec.~\ref{sec:benchmark-metrics}.
We retain each model's mean progress $J_{k,m}$ and success rate separately.
The round record $\mathcal R_k$ stores the shared harness, parent, diagnosis, design note, and all executors' traces and scores.
The evaluator uses this accumulated evidence to select a parent and guide the next revision.
Both improvements and regressions remain available, allowing later rounds to revisit earlier designs and investigate unsuccessful changes.
Supp.~S3 specifies the evidence, diagnostic tools, plugin interface, and validation checks.


\begin{table*}[t]
\centering\small
\setlength{\tabcolsep}{4.2pt}
\caption{\textbf{Benchmark results of five VLMs on \method{}.} $P$: task progress; SR: success rate (\%). VQA averages the four conditions with cognitive probes, and Overall follows Eq.~\eqref{eq:overall-score}. All scores are on a 0--100 scale; higher is better.}
\label{tab:benchmark-results}
\begin{tabular*}{\textwidth}{@{\extracolsep{\fill}}lcc cc cc cc cc cc@{}}
\toprule
 & & & \multicolumn{2}{c}{ID} & \multicolumn{2}{c}{Visual (V)} & \multicolumn{2}{c}{Semantic (S)} & \multicolumn{2}{c}{Behavioral (B)} & \multicolumn{2}{c}{Recovery (REC)} \\
\cmidrule(lr){4-5}\cmidrule(lr){6-7}\cmidrule(lr){8-9}\cmidrule(lr){10-11}\cmidrule(lr){12-13}
Model & Overall & VQA & $P$ & SR & $P$ & SR & $P$ & SR & $P$ & SR & $P$ & SR \\
\midrule
GPT-6.1 Sol & \textbf{45.6} & \textbf{71.4} & \textbf{34.5} & \textbf{23.3} & \textbf{33.7} & \textbf{20.8} & \textbf{39.6} & \textbf{25.0} & \textbf{32.9} & \textbf{17.5} & \textbf{31.8} & \textbf{24.2} \\
DeepSeek-V4.1 Flash & 34.4 & 65.9 & 19.9 & 11.7 & 19.6 & 11.1 & 22.6 & 12.5 & 22.2 & 12.7 & 20.0 & 13.6 \\
MiniMax-M3.1 Flash & 28.8 & 56.4 & 16.9 & 9.2 & 17.3 & 9.7 & 16.9 & 9.7 & 19.0 & 9.5 & 15.0 & 12.1 \\
GLM-5.3 Flash & 28.3 & 59.1 & 14.5 & 9.2 & 13.9 & 8.3 & 15.5 & 9.7 & 17.4 & 7.9 & 13.9 & 9.1 \\
GPT-6 Luna & 24.8 & 58.5 & 8.9 & 5.0 & 7.4 & 6.9 & 12.2 & 9.7 & 7.9 & 6.3 & 15.6 & 12.1 \\
\bottomrule
\end{tabular*}
\end{table*}

\begin{table*}[t]
\centering\small
\setlength{\tabcolsep}{4.0pt}
\renewcommand{\arraystretch}{1.12}
\caption{\textbf{Fine-grained cognitive evaluation on \method{}.} ID results on a 0--100 scale. Each dimension averages applicable tasks with equal weights; ID VQA follows Sec.~\ref{sec:benchmark-metrics}. Process probes score unreached checkpoints as zero. Best in bold.}
\label{tab:vqa-results}
\begin{tabular}{@{}lrrrrrrrrr@{}}
\toprule
 & & \multicolumn{6}{c}{Initial-state probes} & \multicolumn{2}{c}{Process probes} \\
\cmidrule(lr){3-8}\cmidrule(l){9-10}
Model & ID VQA & \shortstack{Basic\\perception} & \shortstack{3D\\geometry} & \shortstack{2D\\pointing} & \shortstack{Task\\underst.} & Planning & \shortstack{Grasp/place\\region} & \shortstack{Stage\\done} & \shortstack{Next\\step} \\
\midrule
GPT-6.1 Sol & \textbf{72.3} & \textbf{91.6} & \textbf{61.7} & 89.4 & \textbf{85.1} & \textbf{67.1} & 64.9 & \textbf{34.4} & \textbf{35.8} \\
DeepSeek-V4.1 Flash & 63.4 & 73.8 & 48.2 & 85.1 & 82.3 & 54.6 & 70.8 & 17.4 & 18.7 \\
MiniMax-M3.1 Flash & 54.2 & 70.5 & 58.4 & \textbf{91.9} & 61.8 & 19.9 & 65.4 & 14.3 & 15.3 \\
GLM-5.3 Flash & 56.9 & 71.3 & 58.8 & 90.0 & 67.8 & 32.8 & \textbf{72.4} & 11.3 & 12.6 \\
GPT-6 Luna & 53.4 & 65.6 & 61.4 & 89.4 & 60.4 & 37.7 & 68.0 & 6.9 & 8.7 \\
\bottomrule
\end{tabular}
\end{table*}

\section{Experiments and Analysis}
\label{sec:experiments}

We first compare VLMs on the benchmark, then connect their capability profiles to execution outcomes, and finally evaluate whether diagnosis-guided harness revisions improve robot control.

\subsection{Experimental Setup}
\label{sec:setup}

\noindent\textbf{Benchmark.} We evaluated five VLMs, each at a fixed reasoning effort: GPT-6.1 Sol (\emph{xhigh}), GPT-6 Luna (\emph{xhigh}), DeepSeek-V4.1 Flash (\emph{high}), GLM-5.3 Flash (\emph{high}), and MiniMax-M3.1 Flash (\emph{high}).
We refer to them below as GPT-6.1 Sol, GPT-6 Luna, DeepSeek, GLM, and MiniMax.
Each model ran 391 cases across 24 tasks: 120 in ID, 72 under visual shift, 72 under semantic shift, 63 under behavioral shift, and 64 in failure recovery.
Models used the same benchmark harness, case definitions, execution budgets, and scoring protocol from Sec.~\ref{sec:benchmark}.
We report the overall score, VQA capability scores, task progress $P$, and success rate (SR); all scores use a 0--100 scale and higher is better.

\noindent\textbf{Agentic evaluation.} GPT-6 Astra (\emph{max}) served as evaluator for three fixed executors: GPT-6.1 Sol, DeepSeek, and MiniMax.
Starting from the benchmark harness $H_0$, it produced five revisions, $H_1$ through $H_5$, using joint diagnostic evidence from the three models.
Every round used one shared harness and the same 100 refinement cases, comprising ten tasks with ten layouts each.
The executors, budgets, and scoring protocol remained fixed.
We measured progress and SR on this panel, and capability probes served as diagnostic evidence for the evaluator.
To assess transfer, we evaluated the frozen $H_5$ against $H_0$ on five benchmark tasks excluded from refinement, with five cases per task and executor.

\subsection{Benchmark Leaderboard}
\label{sec:results-benchmark}

\begin{figure*}[t]
\centering
\includegraphics[width=\textwidth]{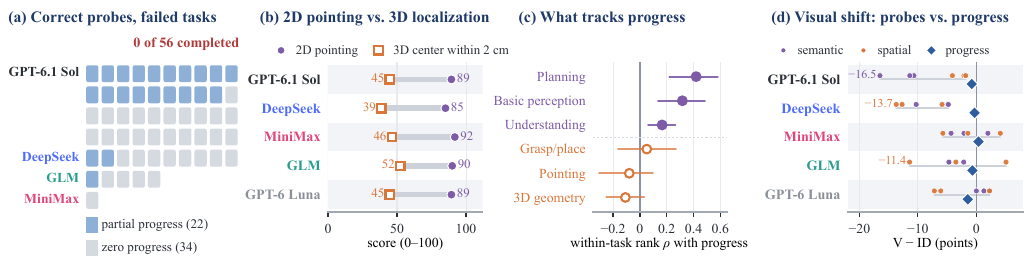}
\caption{\textbf{Capability probes locate where execution breaks down.}
(a) ID cases with every basic-perception, task-understanding, and planning probe correct, one square each; none succeeds.
(b) 2D pointing score versus the share of 3D object-center estimates within 2\,cm.
(c) Within-task rank correlation of each capability with progress and 95\% task-bootstrap intervals for \textcolor[HTML]{7D5BA6}{semantic} and \textcolor[HTML]{D9773A}{spatial} capabilities.
(d) Visual-shift-minus-ID change of capability scores (dots) and progress (\textcolor[HTML]{2F5E9E}{diamonds}).}
\label{fig:capability-execution}
\end{figure*}

\begin{table*}[t]
\centering\footnotesize
\setlength{\tabcolsep}{3pt}
\caption{\textbf{Diagnosis-guided harness revisions improve all three executors.}
Each version revises its archived parent and is evaluated unchanged with every executor on the 100 refinement cases (top) and on 25 cases per executor from five tasks excluded from refinement (bottom). $P$: task progress (0--100); SR: success rate (\%).}
\label{tab:evaluator-results}
\begin{tabular*}{\textwidth}{@{\extracolsep{\fill}}llll rr rr rr@{}}
\toprule
 & & & & \multicolumn{2}{c}{GPT-6.1 Sol} & \multicolumn{2}{c}{DeepSeek} & \multicolumn{2}{c}{MiniMax} \\
\cmidrule(lr){5-6}\cmidrule(lr){7-8}\cmidrule(l){9-10}
Version & Parent & Diagnosed bottleneck & Revision & $P$ & SR & $P$ & SR & $P$ & SR \\
\midrule
\multicolumn{10}{@{}l}{\textit{Refinement tasks}}\\
$H_0$ & -- & -- & Benchmark harness & 8.2 & 0 & 2.3 & 0 & 1.8 & 0 \\
$H_1$ & $H_0$ & Control budget spent on full reaches & Bounded servo, measured-state card & 18.7 & 12 & 3.3 & 0 & 3.3 & 1 \\
$H_2$ & $H_1$ & Plans lost at context compaction & Persistent episode memory & 22.9 & 16 & 3.4 & 1 & 5.3 & 2 \\
$H_3$ & $H_2$ & One request per repeated motion & Action batching, image zoom & 23.3 & 15 & 7.6 & 4 & 4.6 & 2 \\
$H_4$ & $H_3$ & False grasp retention & Finger projections, pick-and-lift macro & 7.5 & 6 & 3.7 & 1 & 1.6 & 0 \\
$H_5$ & $H_3$ & Metric control from RGB per step & Object-level skills, holding/empty feedback & \textbf{27.1} & \textbf{19} & \textbf{16.1} & \textbf{11} & \textbf{15.7} & \textbf{11} \\
\midrule
\multicolumn{10}{@{}l}{\textit{Tasks excluded from refinement}}\\
$H_0$ & -- & -- & Benchmark harness & 34.4 & 32 & 19.2 & 12 & 18.6 & 12 \\
$H_5$ & -- & -- & Frozen final harness & \textbf{46.4} & \textbf{44} & \textbf{32.0} & \textbf{32} & \textbf{24.0} & \textbf{24} \\
\bottomrule
\end{tabular*}
\end{table*}

\noindent\textbf{Strong VLMs still struggle with task completion.} GPT-6.1 Sol leads the benchmark with an overall score of 45.6, followed by DeepSeek at 34.4 (Table~\ref{tab:benchmark-results}).
The progress ranking remains the same in ID and under the three distribution shifts, but even GPT-6.1 Sol succeeds in only 23.3\% of ID cases.
Recovery is also challenging: the highest progress and SR are 31.8 and 24.2\%, respectively.
VQA and execution rankings differ: MiniMax has the lowest VQA score, 56.4, yet ranks third in progress in ID and all shifts.

\noindent\textbf{Capability profiles distinguish models beyond the overall ranking.} GPT-6.1 Sol leads basic perception, task understanding, and planning, but no model dominates every capability (Table~\ref{tab:vqa-results}).
MiniMax obtains the highest pointing score, 91.9, while GLM leads grasp/placement-region judgments at 72.4.
Planning separates models differently from execution: GPT-6 Luna scores 37.7, above GLM and MiniMax, despite having the lowest ID progress.
The process-probe scores are lower across models, reflecting both whether execution reaches a checkpoint and how well the model reads the state there.

\subsection{Capability--Execution Diagnosis}
\label{sec:results-capability}

\noindent\textbf{Correct judgments do not ensure execution.}
Of the 600 ID model--case pairs, 56 answer every applicable basic-perception, task-understanding, and planning probe correctly, and none of them completes the task (Fig.~\ref{fig:capability-execution}a).
Of these, 34 make no progress and 22 stop after partial progress; GPT-6.1 Sol alone contributes 40 cases.
These paired results reveal execution failures despite correct probe answers under the same initial scene conditions.

\noindent\textbf{Accurate 2D pointing does not yield grasp-usable 3D locations.}
All five models score 85.1--91.9 in pointing, yet only 38.7--52.4\% of their 3D object-center estimates fall within 2\,cm of the target (Fig.~\ref{fig:capability-execution}b).
GPT-6.1 Sol and GPT-6 Luna both score 89.4 in pointing and 44.8\% in 3D localization, while their ID progress is 34.5 and 8.9.
The models locate objects in the image but not precisely in the workspace, which is the quantity a grasp or placement requires.

\noindent\textbf{Semantic judgments, not spatial ones, track progress.}
Within a task, models that rank higher in planning, basic perception, and task understanding also make more progress, with $\rho$ of 0.42, 0.32, and 0.17 (Fig.~\ref{fig:capability-execution}c).
Pointing, 3D geometry, and grasp/placement judgments show no such association, and their intervals include zero.
Spatial accuracy is uniformly low (Fig.~\ref{fig:capability-execution}b), so it limits every model without separating them; choosing and ordering the right actions determines which model progresses further.

\noindent\textbf{Probes reveal degradation that outcomes hide.}
Under visual shift, GPT-6.1 Sol loses 16.5 points in planning, 10.7 in basic perception, and 11.4 in understanding, while progress changes by $-0.8$ (Fig.~\ref{fig:capability-execution}d).
DeepSeek loses 13.7 points in pointing with a progress change of $-0.3$.
Across the five models, progress moves by at most 1.5 points, whereas individual capability scores move by up to 16.5.
An outcome-only evaluation would report these models as robust to visual shift; the probes identify which judgments degrade.
Supp.~S4 details each analysis.

\subsection{Agentic Evaluator Results}
\label{sec:results-evolution}

\begin{table}[t]
\centering\footnotesize
\setlength{\tabcolsep}{3.5pt}
\renewcommand{\arraystretch}{0.92}
\caption{\textbf{$H_5$ places all three executors above most VLA and WAM baselines.} Mean $P$ and SR (\%) over the ten refinement tasks; baselines from RoboDojo-Sim~\cite{chen2026robodojo}.}
\label{tab:robodojo-baselines}
\begin{tabular}{@{}llr@{\hspace{4pt}}lr@{}}
\toprule
Method & Type & \multicolumn{2}{l}{Progress $P$} & SR \\
\midrule
GPT-6 Astra & VLM & 35.9 & \textcolor{black!40}{\rule[-0.15ex]{1.496cm}{1.35ex}} & 28.8 \\
\rowcolor{cogblue!9}\textbf{GPT-6.1 Sol + $H_5$} & Ours & \textbf{27.1} & \textcolor{cogblue}{\rule[-0.15ex]{1.129cm}{1.35ex}} & \textbf{19.0} \\
OpenWAM-$\alpha$ & WAM & 21.6 & \textcolor{evoteal!75}{\rule[-0.15ex]{0.900cm}{1.35ex}} & 15.4 \\
\rowcolor{cogblue!9}\textbf{DeepSeek + $H_5$} & Ours & \textbf{16.1} & \textcolor{cogblue}{\rule[-0.15ex]{0.671cm}{1.35ex}} & \textbf{11.0} \\
\rowcolor{cogblue!9}\textbf{MiniMax + $H_5$} & Ours & \textbf{15.7} & \textcolor{cogblue}{\rule[-0.15ex]{0.654cm}{1.35ex}} & \textbf{11.0} \\
X-VLA & VLA & 15.2 & \textcolor{execorange!75}{\rule[-0.15ex]{0.633cm}{1.35ex}} & 9.8 \\
$\pi_{0.5}$ & VLA & 13.2 & \textcolor{execorange!75}{\rule[-0.15ex]{0.550cm}{1.35ex}} & 7.7 \\
GPT-6.1 Sol + $H_0$ & Ours & 8.2 & \textcolor{cogblue!40}{\rule[-0.15ex]{0.342cm}{1.35ex}} & 0.0 \\
X-WAM & WAM & 6.8 & \textcolor{evoteal!75}{\rule[-0.15ex]{0.283cm}{1.35ex}} & 2.6 \\
$\pi_0$ & VLA & 6.3 & \textcolor{execorange!75}{\rule[-0.15ex]{0.262cm}{1.35ex}} & 3.2 \\
Fast-WAM & WAM & 4.4 & \textcolor{evoteal!75}{\rule[-0.15ex]{0.183cm}{1.35ex}} & 2.3 \\
GR00T N1.7 & VLA & 1.7 & \textcolor{execorange!75}{\rule[-0.15ex]{0.071cm}{1.35ex}} & 0.3 \\
DeepSeek-V4.1 Flash$^{\dagger}$ & VLM & 1.4 & \textcolor{black!40}{\rule[-0.15ex]{0.058cm}{1.35ex}} & 0.0 \\
OpenVLA-OFT & VLA & 0.2 & \textcolor{execorange!75}{\rule[-0.15ex]{0.020cm}{1.35ex}} & 0.0 \\
\bottomrule
\end{tabular}
\par\vspace{1pt}{\scriptsize $^{\dagger}$Official RoboDojo result, separate from our evaluation.}
\end{table}

\noindent\textbf{Harness refinement improves all three executors.}
After five rounds, the shared harness raises progress from 8.2 to 27.1 for GPT-6.1 Sol, from 2.3 to 16.1 for DeepSeek, and from 1.8 to 15.7 for MiniMax (Table~\ref{tab:evaluator-results}), and success rates rise from zero to 19\%, 11\%, and 11\%.
The frozen $H_5$ also improves all three executors on five held-out tasks.

\noindent\textbf{The final harness surpasses most VLA and WAM policies.}
On the ten refinement tasks, GPT-6.1 Sol with $H_5$ exceeds every VLA and WAM baseline in Table~\ref{tab:robodojo-baselines} and most policies on the RoboDojo leaderboard, and approaches the official GPT-6 Astra result, 27.1 \vs 35.9 in progress.
For DeepSeek-V4.1 Flash, $H_5$ reaches 16.1 progress and 11\% SR, against the official 1.4 and 0\%.

\noindent\textbf{Each revision targets a diagnosed bottleneck.}
The baseline diagnosis agrees with Sec.~\ref{sec:results-capability}: GPT-6.1 Sol understands the tasks, but 82 of 100 episodes end at control or step budgets, spent on full-trajectory reaches for small corrections.
The bounded servo and measured-state card of $H_1$ more than double its progress.
$H_2$ follows traces in which the executor rereads empty notes after context compaction and re-grounds objects it has already moved; persistent episode memory raises GPT-6.1 Sol to 22.9.
Batching in $H_3$ helps DeepSeek, from 3.4 to 7.6, but not GPT-6.1 Sol, and $H_4$ routes long transports back to planned reaches, so GPT-6.1 Sol again exhausts the control budget and falls to 7.5.
The evaluator therefore revises $H_3$ rather than $H_4$.
In the archived $H_2$ traces, 32\% of gripper closures lift nothing and each pick takes about ten model decisions, so $H_5$ replaces step-wise metric control with object-level scan, pick, place, and press skills.
Pick localizes the target from two views and reports holding or empty from finger-joint measurements, while the executor still selects every object, destination, arm, and order.
These changes address the two weaknesses identified in Sec.~\ref{sec:results-capability}, 3D localization and tracking of the physical state, and give the best result for every executor.
Supp.~S5 details all rounds and transfer cases.


\section{Conclusion}
\label{sec:conclusion}

We introduced \method{}, a benchmark and agentic evaluation framework for VLM-driven robot control that pairs task-aligned visual questions with environment-grounded progress and success across 24 bimanual tasks, distribution shifts, and failure recovery.
Our study of five VLMs reveals gaps between correct initial judgments and successful execution, alongside weaknesses in spatial grounding.
These diagnostics guide an agentic evaluator whose harness revisions improve three fixed executors over five rounds and also transfer to tasks excluded from refinement.

\section*{LLM Usage Statement}
OpenAI GPT models assisted with manuscript editing, wording refinement, consistency checks, and formatting.
LLMs also assisted with project setup and selected code components, and Claude assisted with figure preparation.
The authors led the research and carried out the main experimental work and analysis of the results.
The authors take responsibility for the final content and conclusions.

\clearpage
\raggedbottom
\microtypesetup{activate=true}
\setcounter{section}{0}
\setcounter{subsection}{0}
\setcounter{figure}{0}
\setcounter{table}{0}
\setcounter{equation}{0}
\renewcommand{\theHsection}{supp.\arabic{section}}
\renewcommand{\theHfigure}{supp.\arabic{figure}}
\renewcommand{\theHtable}{supp.\arabic{table}}
\renewcommand{\theHequation}{supp.\arabic{equation}}
\renewcommand{\thesection}{S\arabic{section}}
\renewcommand{\thefigure}{S\arabic{figure}}
\renewcommand{\thetable}{S\arabic{table}}
\renewcommand{\theequation}{S\arabic{equation}}

\setlist{nosep,leftmargin=1.2em}
\captionsetup{font=small,labelfont=bf,labelsep=period,skip=4pt}
\setlength{\textfloatsep}{10pt plus 2pt minus 2pt}
\setlength{\dbltextfloatsep}{10pt plus 2pt minus 2pt}
\renewcommand{\topfraction}{0.95}
\renewcommand{\dbltopfraction}{0.95}
\renewcommand{\textfraction}{0.04}
\renewcommand{\floatpagefraction}{0.8}
\renewcommand{\dblfloatpagefraction}{0.8}
\setcounter{dbltopnumber}{3}
\setcounter{topnumber}{3}
\makeatletter 
\setlength{\@fptop}{0pt}\setlength{\@fpsep}{12pt plus 2pt}\setlength{\@fpbot}{0pt plus 1fil}
\setlength{\@dblfptop}{0pt}\setlength{\@dblfpsep}{12pt plus 2pt}\setlength{\@dblfpbot}{0pt plus 1fil}
\makeatother

\pdfbookmark[0]{Supplementary Material}{supplementary-material}
\maketitlesupplementary
\let\arxivOriginalInput\input
\renewcommand{\input}[1]{%
  \ifstrequal{#1}{figures/tikz_protocol}{\includegraphics{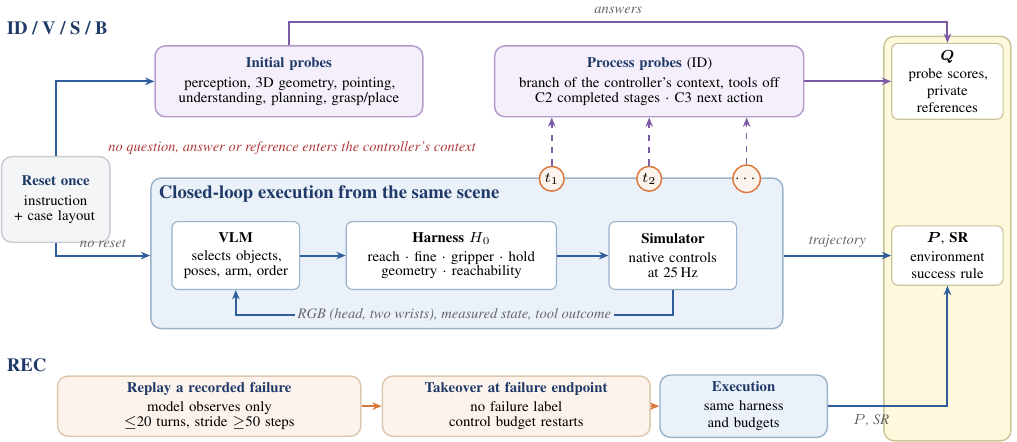}}{%
  \ifstrequal{#1}{figures/tikz_aggregation}{\includegraphics{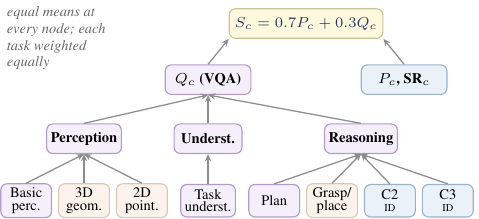}}{%
  \ifstrequal{#1}{figures/tikz_evaluator}{\includegraphics{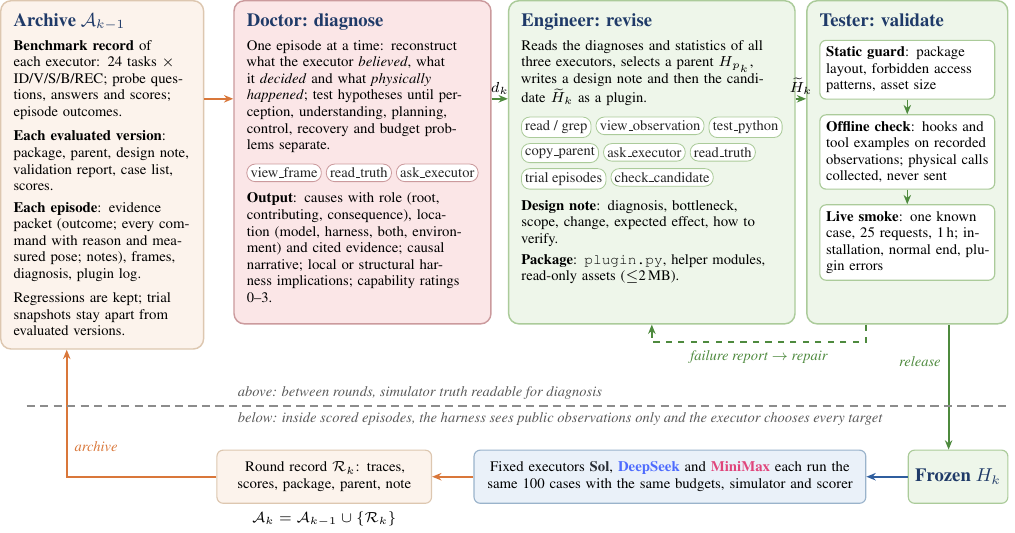}}{%
  \ifstrequal{#1}{figures/tikz_plugin}{\includegraphics{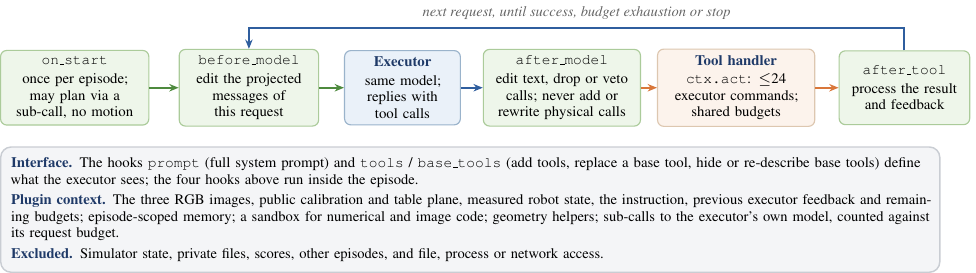}}{%
  \arxivOriginalInput{#1}}}}}}
\noindent This supplement specifies the benchmark and the agentic evaluator in full and details the analyses referenced in the main paper.
Sections S1 and S2 specify the 24 tasks, the evaluated conditions, the probes, the execution protocol and the scoring.
Section S3 specifies how the evaluator reads evidence, revises the harness and validates a candidate.
Section S4 gives the selection rule and statistic behind each diagnostic finding of the main paper (Sec.~5.3).
Section S5 reports the harness refinement study version by version for GPT-6.1 Sol, one of the three fixed executors that share every harness version.
Table~\ref{tab:s0-map} links each pointer in the main paper to the place where it is answered.

All benchmark statistics come from the 1,955 benchmark episodes of the five models (391 cases each); all refinement statistics come from the 600 GPT-6.1 Sol episodes of $H_0$--$H_5$ (100 per version).
The five VLMs are those of the main paper, each at a fixed reasoning effort: GPT-6.1 Sol (\emph{xhigh}), GPT-6 Luna (\emph{xhigh}), DeepSeek-V4.1 Flash (\emph{high}), GLM-5.3 Flash (\emph{high}) and MiniMax-M3.1 Flash (\emph{high}); the agentic evaluator is GPT-6 Astra (\emph{max}).
We refer to the five executors as GPT-6.1 Sol, GPT-6 Luna, DeepSeek, GLM and MiniMax, and every figure draws them in the same colours: \textcolor{solc}{\textbf{GPT-6.1 Sol}}, \textcolor{dsc}{\textbf{DeepSeek}}, \textcolor{mmc}{\textbf{MiniMax}}, \textcolor{glmc}{\textbf{GLM}} and \textcolor{lunac}{\textbf{GPT-6 Luna}}.
Task names in \newtask{\textbf{bold navy}} mark the seven tasks introduced in this work.

\begin{table}[h]
\centering\scriptsize
\setlength{\tabcolsep}{3pt}
\caption{\textbf{Where each main-paper pointer is answered.}}
\label{tab:s0-map}
\begin{tabular}{@{}>{\raggedright\arraybackslash}p{0.17\columnwidth}>{\raggedright\arraybackslash}p{0.53\columnwidth}>{\raggedright\arraybackslash}p{0.22\columnwidth}@{}}
\toprule
Main paper & Content & Here \\
\midrule
\S3.1 & Task descriptions, sources, success and progress; every evaluated OOD variant; recovery cases & \sref{sec:s1}, Figs.~\ref{fig:s1-atlas}--\ref{fig:s1-recovery} \\
\S3.2 & Task-specific question templates, answer formats, applicability & \sref{sec:s2-probes}, Fig.~\ref{fig:s2-templates}, Table~\ref{tab:s2-catalog} \\
\S3.3 & Probe and control flow, tools, budgets & \sref{sec:s2-flow}, \sref{sec:s2-tools} \\
\S3.4 & Scoring rules, geometric criteria and their calibration, aggregation & \sref{sec:s2-scoring}, Figs.~\ref{fig:s2-criteria},~\ref{fig:s2-calibration} \\
\S4.3 & Evidence and archive, diagnostic tools and prompts, plugin interface, permissions, validation & \sref{sec:s3} \\
\S5.3 & Filters and statistics of the four diagnostic analyses & \sref{sec:s4} \\
\S5.4 & All rounds, diagnosis-to-revision chain, transfer cases, external baselines & \sref{sec:s5} \\
\bottomrule
\end{tabular}
\end{table}

\section{Task Suite and Evaluation Conditions}
\label{sec:s1}

\subsection{Tasks}
\label{sec:s1-tasks}

\begin{figure*}[tp]
\centering
\includegraphics[width=\textwidth]{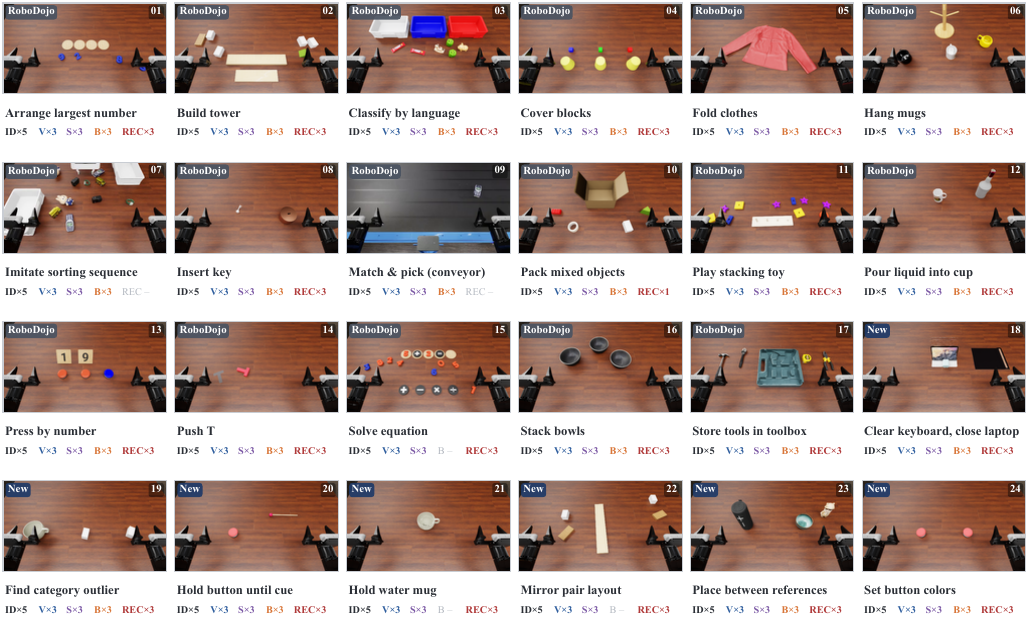}
\caption{\textbf{The 24 tasks and their evaluated cases.} Head-camera view of the first ID layout of every task, cropped to the workspace. Seventeen tasks come from RoboDojo (cited in the main paper) and seven are introduced in this work (\textcolor{navy}{\textbf{New}}). The strip under each name gives the number of cases per condition ($\times n$); a dash marks a condition that does not contain the task.}
\label{fig:s1-atlas}
\end{figure*}

The suite runs in Isaac Sim with a dual-arm ARX~X5 robot observed by one head camera and two wrist cameras (Fig.~\ref{fig:s1-atlas}).
The 17 RoboDojo tasks cover ordered placement (arrange, classify, imitate, pack, store), stacking and assembly (build tower, stack bowls, stacking toy), insertion (insert key), deformable objects (fold clothes), dynamic or fluid interaction (conveyor, pour), pushing (push T), button sequences (press by number) and symbolic choice (solve equation).
The seven new tasks isolate decisions that the inherited tasks mix with long manipulation sequences: a category judgment (find category outlier), a relation between objects (place between references, mirror pair layout), a prerequisite (clear keyboard before closing the laptop), a timed release (hold button until cue), state tracking over repeated presses (set button colors) and a holding constraint (hold water mug).
Table~\ref{tab:s1-tasks} states the goal and the terminal conditions of every task as checked by its environment, together with the native control limit used by all models.

\begin{table*}[tp]
\centering\scriptsize
\setlength{\tabcolsep}{3.2pt}
\renewcommand{\arraystretch}{1.05}
\caption{\textbf{Goals and success conditions.} R: RoboDojo task; N: introduced in this work. Conditions paraphrase the environment's terminal check; tolerances are those of the native rule. \emph{Limit}: native control steps per episode (25\,Hz); every model also has 200 model requests and 4\,h of wall time.}
\label{tab:s1-tasks}
\begin{tabular}{@{}r>{\raggedright\arraybackslash}p{0.17\textwidth}c>{\raggedright\arraybackslash}p{0.66\textwidth}r@{}}
\toprule
& Task & Src & Goal and success condition & Limit \\
\midrule
1 & Arrange largest number & R & Place the digit blocks on the pads, left to right, so that they read the largest number; correct pad and orientation for every digit, grippers released. & 1,050 \\
2 & Build tower & R & Build the prescribed tower from wooden blocks and boards; every layer supported, aligned and stable. & 1,050 \\
3 & Classify by language & R & Put every object of each named category into its instructed basket (left, middle, right), below the rim and without objects of another category; reset the arms. & 1,100 \\
4 & Cover blocks & R & Cover the three blocks with cups from left to right, then uncover them in the instructed colour order; blocks may not be displaced. & 800 \\
5 & Fold clothes & R & Fold the sleeves and the lower part in the instructed order along the reference fold lines; reset the arms. & 500 \\
6 & Hang mugs & R & Hang every mug by its handle on the rack; mugs stable and released. & 800 \\
7 & Imitate sorting sequence & R & Observe the demonstrated placement order, then place the corresponding objects into the basket in the same order. & 1,600 \\
8 & Insert key & R & Hand the key to the other arm and insert it: depth $\geq$2.5\,cm, XY error $\leq$7\,mm, upright within $7^\circ$, aligned with the slot within $30^\circ$. & 300 \\
9 & Match \& pick (conveyor) & R & Remember the first object on the conveyor and lift the matching object when it reappears; success requires a lift of more than 10\,cm. & 700 \\
10 & Pack mixed objects & R & Place the four named objects into the box in the instructed order, releasing and stabilising each one before the next; finish with both arms home. & 1,200 \\
11 & Play stacking toy & R & Put each group of shaped pieces on its matching peg in the instructed group order, finishing one group before the next; reset the arms. & 1,200 \\
12 & Pour liquid into cup & R & Pour the liquid from the bottle into the cup; the environment checks the transferred particles. & 400 \\
13 & Press by number & R & Press each red button as many times as its number card shows, each followed by the blue confirmation press; extra presses fail; reset the arms. & 700 \\
14 & Push T & R & Push the T-shaped block onto the grey T pad without lifting it (7\,mm, $7^\circ$). & 600 \\
15 & Solve equation & R & Choose the missing digit or operator that completes the equation and place it on the empty pad; reset the arms. & 300 \\
16 & Stack bowls & R & Stack the three bowls in any valid nesting order, upright and released. & 800 \\
17 & Store tools in toolbox & R & Place hammer, wrench, pliers and tape measure into their matching slots in the instructed order, releasing each tool before the next; reset the arms. & 900 \\
\midrule
18 & \newtask{Clear keyboard, close laptop} & N & Move every keyboard object fully onto the mouse mat and leave it released and stable for 0.5\,s before the lid moves; then close the lid to within $10^\circ$ and release it for 0.5\,s; the laptop base may move at most 2\,cm. & 2,000 \\
19 & \newtask{Find category outlier} & N & Lift the one object whose category differs from the other two by $\geq$8\,cm and hold it clear of the table for 0.5\,s; the other two stay within 2\,cm. & 2,000 \\
20 & \newtask{Hold button until cue} & N & Press the button with the mallet head (contact within 1.5\,cm of its centre), hold until the colour cue, release within 1\,s and leave it untouched for 0.5\,s; early release or a second press fails. & 2,000 \\
21 & \newtask{Hold water mug} & N & Raise the water-filled mug 8--12\,cm and hold it clear of the table for 1\,s; once it rises 1\,cm it must stay within $8^\circ$ of upright and keep its water. & 2,000 \\
22 & \newtask{Mirror pair layout} & N & Place both loose objects at the reflection of the reference pair across the long board's centreline (within 1.5\,cm, short object's axis within $15^\circ$), released for 0.5\,s; references move less than 1\,cm and $3^\circ$. & 2,000 \\
23 & \newtask{Place between references} & N & Put the figurine on the table within 5\,cm of the midpoint of the two references with $\geq$2\,cm clearance, released and stable for 0.5\,s; references move less than 2\,cm. & 2,000 \\
24 & \newtask{Set button colors} & N & Bring each button to its requested colour through complete press--release cycles (red\,$\to$\,blue\,$\to$\,green\,$\to$\,red), finishing released and untouched for 0.5\,s; any order, extra presses can be corrected. & 2,000 \\
\bottomrule
\end{tabular}
\end{table*}

\subsection{Success and partial progress}
\label{sec:s1-progress}

\begin{figure*}[tp]
\centering
\includegraphics[width=\textwidth]{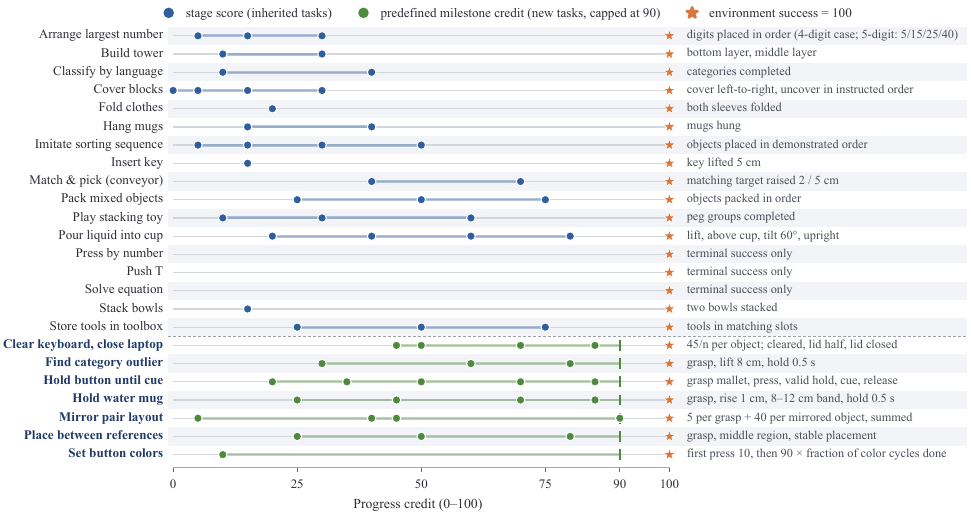}
\caption{\textbf{Progress definitions of all 24 tasks.} Dots give the credit of each reached stage on the 0--100 scale; the star is environment success. \textcolor{aBlue}{Blue}: stage scores of the inherited tasks. \textcolor{aGreen}{Green}: predefined milestones of the new tasks, capped at 90 (tick). Tasks without dots score only success. Right: what the stages measure.}
\label{fig:s1-ladders}
\end{figure*}

A successful episode scores 100.
Otherwise its progress is the credit of the stages it reached (Fig.~\ref{fig:s1-ladders}).
The 17 inherited tasks use their stage scores, which count completed task stages under the same geometric checks as success.
Three inherited tasks have no partial stages (push T, press by number, solve equation), so their progress is binary.

The seven new tasks receive predefined milestone credit, evaluated with the geometric predicates of the task's own success rule.
A grasp milestone requires the object's measured \emph{held-by} signal to persist for 0.2\,s, and milestones count only before an irreversible failure.
Sequential ladders take the highest reached credit; \emph{mirror pair layout} sums the credit of its two independent objects; \emph{clear keyboard} takes the larger of the summed per-object credit ($45/n$ for $n$ objects) and the reached lid stage; \emph{set button colors} gives 10 for the first press and otherwise 90 times the fraction of required colour cycles completed.
Non-success credit is capped at 90, so partial progress never equals success.

\begin{table}[tbp]
\centering\scriptsize
\setlength{\tabcolsep}{2.5pt}
\caption{\textbf{The three behavioral cases of each task.} Physics cases change the object masses (case~1) and raise (static/dynamic friction 0.78/1.95, case~2) or lower (0.42/1.05, case~3) the friction of the manipulated objects.}
\label{tab:s1-behavior}
\begin{tabular}{@{}>{\raggedright\arraybackslash}p{0.26\columnwidth}>{\raggedright\arraybackslash}p{0.70\columnwidth}@{}}
\toprule
Task & Cases 1 / 2 / 3 \\
\midrule
\multicolumn{2}{@{}l}{\textit{Rule or order}}\\
Classify by lang. & new category-to-basket assignments (watch/car/pepper; watch/wooden toy/chocolate bar; chocolate bar/wooden toy/car) \\
Cover blocks & uncover order red--blue--green / blue--green--red / green--red--blue \\
Fold clothes & fold orders L--lower--R / R--lower--L / lower--R--L \\
Imitate sorting & a different recorded demonstration per case; ID instruction \\
Pack mixed obj. & new object sets (Lego bricks, cube) in three orders \\
Play stacking toy & three new group orders and group sizes \\
Store tools & orders hammer--tape--pliers--wrench / pliers--hammer--tape--wrench / hammer--pliers--tape--wrench \\
Set button colors & target colours blue/blue, red/red, red/blue \\
Hold button & 1: release deadline 0.5\,s (2, 3: physics below) \\
\midrule
\multicolumn{2}{@{}l}{\textit{Composition}}\\
Arrange largest no. & three different digit sets \\
Press by number & three different number-card pairs \\
Hang mugs & four mugs instead of three \\
Find cat.\ outlier & triplets 2 bottles + mug, 2 blocks + bottle, block + 2 mugs \\
Clear keyboard & three catalogued keyboard-object variants \\
\midrule
\multicolumn{2}{@{}l}{\textit{Physics}}\\
\makecell[l]{Build tower, push T,\\ stack bowls, pour,\\ place between ref.} & 1: masses; 2: raised friction; 3: lowered friction \\
Insert key & 1: key mass 0.25\,kg; 2: + raised friction; 3: 0.15\,kg + raised friction \\
Hold button & 2: mallet friction 0.5; 3: mallet mass $\times$1.5 \\
Match \& pick & conveyor speed variants \\
\bottomrule
\end{tabular}
\end{table}

\subsection{Evaluated distribution shifts}
\label{sec:s1-ood}

\begin{figure*}[tp]
\centering
\includegraphics[width=\textwidth]{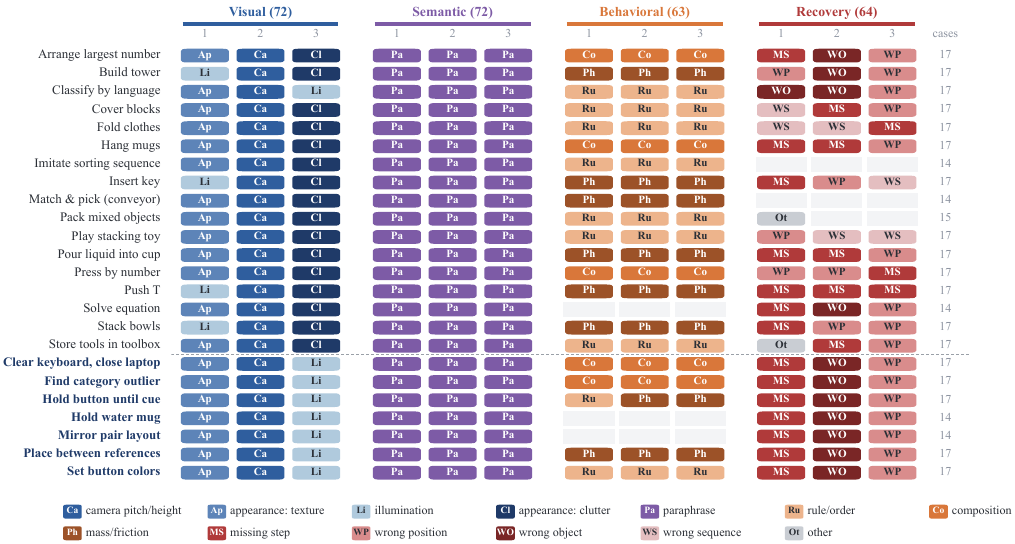}
\caption{\textbf{Every evaluated OOD and recovery case.} One cell per case of the 391-case suite, labelled by the condition axis of the case (visual and behavioral) or by the failure type of the replayed trajectory (recovery). Columns number the three test cases of each condition; grey cells mark cases that do not exist for the task. The right column counts each task's cases over all five conditions.}
\label{fig:s1-conditions}
\end{figure*}

Each task contributes five ID layouts.
Each OOD condition adds three test cases per task that are designed for that condition, in addition to the ID layouts (Fig.~\ref{fig:s1-conditions}).
All 24 tasks receive three visual and three semantic cases.
A behavioral case must change what the task requires, through a rule or order, the objects involved or the physics, while the task's own success check stays meaningful.
For \emph{hold water mug}, \emph{mirror pair layout} and \emph{solve equation}, such changes would redefine the task rather than shift it: a different equation or reference pair is only a new layout, and a different mug or filling would change the success check of \emph{hold water mug}.
These three tasks are therefore evaluated without behavioral cases, and the other 21 tasks receive three each.
Recovery covers 22 tasks with 64 cases: three per task, one for \emph{pack mixed objects}, and none for \emph{imitate sorting sequence} and \emph{match \& pick}.

\begin{figure*}[tp]
\centering
\includegraphics[width=\textwidth]{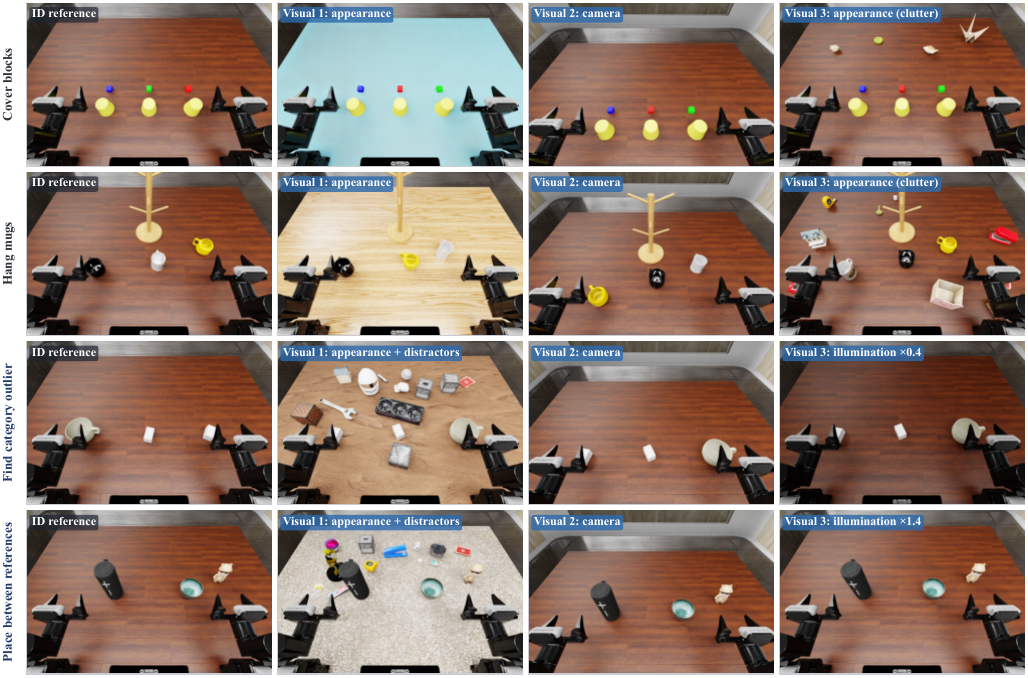}
\caption{\textbf{Visual shifts change what the model sees, not the task.} Initial head views of the ID reference layout and the three visual test cases for four tasks. Labels give the changed factor; illumination labels give the light-intensity factor.}
\label{fig:s1-gallery}
\end{figure*}

\paragraph{Visual (72 cases).}
Each visual case changes the camera (24 cases), the illumination (12) or the appearance of the scene (36) (Fig.~\ref{fig:s1-gallery}).
Camera shifts move the head camera: 20 tasks set its configured orientation to $40^\circ$, and four tasks (imitate, pack, pour, solve equation) raise it by 10\,cm instead (6.7\,cm for pack).
Illumination shifts scale the scene lights by 0.4, 0.6 or 1.4.
Appearance shifts either retexture the table or room surfaces (20 cases) or add clutter (16 cases).
The retextured scenes of six new tasks also contain 12 catalogue distractors placed without collision, and clutter consists of up to 14 catalogue objects or of physical distractors that are part of the layout.
The instruction is the task's standard instruction for that layout and does not mention the visual change.

\paragraph{Semantic (72 cases).}
The three semantic cases rephrase the instruction while keeping the goal, the constraints and the success rule.
For example, the ID instruction of \emph{arrange largest number} becomes ``Use all four digits to make the largest possible number on the pads, reading from left to right. Use every supplied digit once, release the objects, and return both arms home; grasp order is free.''

\paragraph{Behavioral (63 cases).}
Behavioral cases change what the task requires (rule or order, 25 cases), what the scene contains (composition, 15 cases) or the physics (23 cases).
Table~\ref{tab:s1-behavior} lists the change of every case.

\subsection{Failure recovery}
\label{sec:s1-recovery}

\begin{figure*}[tp]
\centering
\includegraphics[width=\textwidth]{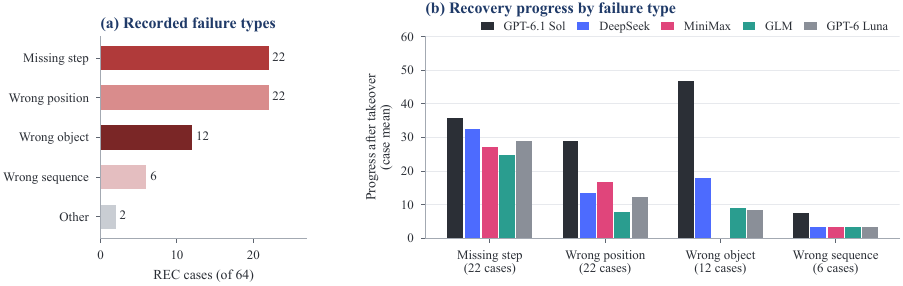}
\caption{\textbf{Recovery cases and what models recover.} (a) Failure types of the 64 replayed recordings. (b) Progress after takeover by failure type, averaged over cases (the leaderboard averages tasks). Counts below the axis give the cases per type.}
\label{fig:s1-recovery}
\end{figure*}

A recovery case starts from a recorded failed demonstration of the task.
The simulator restores the recording's initial scene and replays its applied per-tick joint and gripper targets up to the annotated failure endpoint.
During replay the model observes the live scene for at most 20 observation turns spaced by at least 50 native control steps; it may propose commands, but they are not executed.
At the endpoint the model takes over with the same instruction and tools; it receives neither the failure type nor repair instructions, and its native control budget starts at takeover.
A replay qualifies only if the reproduced state matches the recording at takeover: object displacement since reset within 2\,cm, object tilt-axis error within $60^\circ$ and robot joints within 0.05\,rad.
The 64 recordings cover four main failure types (Fig.~\ref{fig:s1-recovery}a): a missing step (22), a wrong position (22), a wrong object (12) and a wrong sequence (6); two recordings carry other labels.
Progress after takeover depends on the failure type (Fig.~\ref{fig:s1-recovery}b): all models recover part of a missing step, while wrong-sequence failures, which require undoing earlier work, stay near zero.

\section{Cognitive Probes, Execution Protocol, and Scoring}
\label{sec:s2}

\begin{figure*}[tp]
\centering
\includegraphics[width=\textwidth]{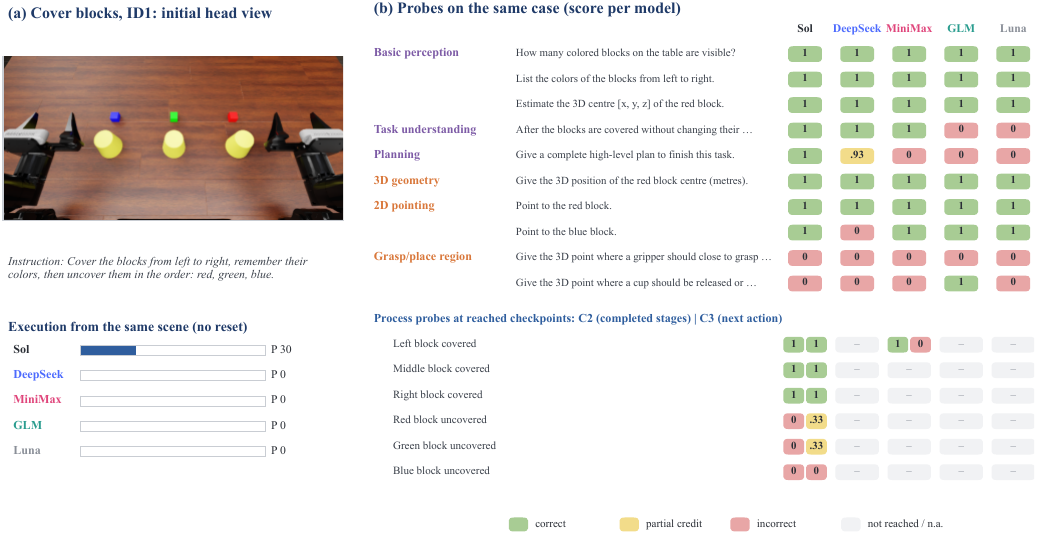}
\caption{\textbf{One case, every measurement.} \emph{Cover blocks} ID1, the example of the main paper (Sec.~3.2): the blocks read blue, green, red from left to right and the instruction asks to uncover red, green, blue. (a) Initial head view, instruction and the progress each model reaches from this scene. (b) Every probe asked on this case with each model's score (questions abbreviated), followed by the process probes at the checkpoints its own execution reached. GPT-6.1 Sol answers every initial semantic probe correctly, misses both grasp/place regions, reaches all six checkpoints and stops at progress 30 after mis-reading the uncovering stages. DeepSeek and MiniMax answer the understanding probe but not the full plan, GLM and GPT-6 Luna miss both, and none of the four makes progress.}
\label{fig:s2-case}
\end{figure*}

\subsection{Probes and answer formats}
\label{sec:s2-probes}

\begin{figure*}[tp]
\centering
\includegraphics[width=\textwidth]{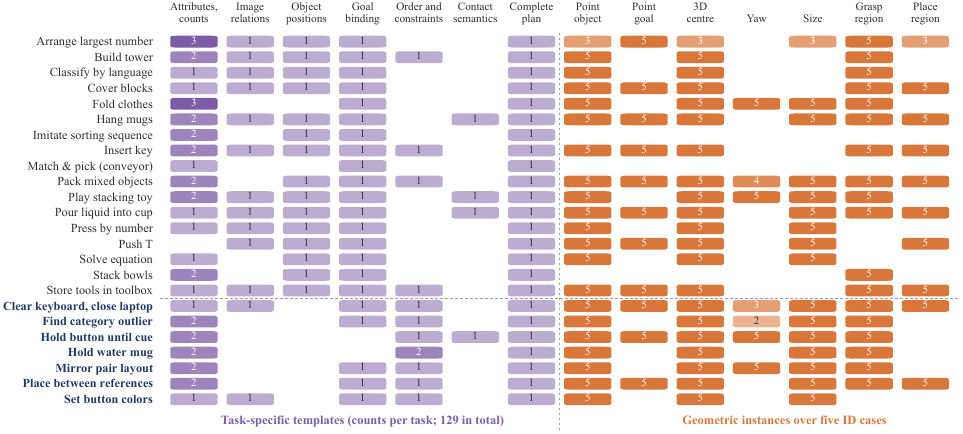}
\caption{\textbf{Probe coverage per task.} Left: number of task-specific templates per subgroup (129 in total). Right: number of scored geometric instances over the five ID cases per template type; blank cells are not applicable (Sec.~\ref{sec:s2-geometry}).}
\label{fig:s2-templates}
\end{figure*}

Figure~\ref{fig:s2-case} shows the probes on one case together with the execution they accompany.
The task-specific bank contains 129 templates over the 24 tasks (Fig.~\ref{fig:s2-templates}, Table~\ref{tab:s2-catalog}); counts, colours, categories, relations and object--goal bindings are instantiated from each case.
Basic-perception templates ask for attributes and counts, relations in the head image and object positions; understanding templates ask for goal bindings, ordering or timing constraints and contact semantics; every task has one planning template that asks for a complete high-level plan.
The geometric bank asks seven template types on the same initial scene: point to the named object, point to the goal, the object's 3D centre, its long-axis yaw and horizontal size, an initial grasp location and a release point.
It yields 1,362 applicable questions, asked identically of every model.

Each question states its observation and a JSON answer schema.
Attribute and relation questions see only the three RGB views, position questions also receive the public camera calibration, and understanding and planning questions receive the instruction. In the geometric bank, pointing questions see only the images, while centre, yaw, size, grasp and release questions also receive the measured robot state, the public calibration and the instruction.
Pixel answers are integer $[u,v]$ in the 640$\times$480 head image; 3D answers are metres in the environment frame used by the robot's tools.
Plans list steps with an action, an object, a goal and typed parameters from a shared vocabulary that does not reveal the case's solution, plus optional precedence edges.
An answer that violates its schema scores 0.
Scoring references are built from the measured reset state and the task program and are stored apart from the public questions.

\subsection{Scoring rules}
\label{sec:s2-scoring}

Counts and categorical answers score 1 for a match after fixed equivalence rules (registered synonyms and unambiguous descriptions) and 0 otherwise.
Sets use one-to-one membership F1 with multiplicities.
Structured facts score $T/(N+F)$ for $T$ matched of $N$ required facts and $F$ incorrect extra facts.
An ordered list combines membership and the order of comparable reference pairs,
\begin{equation}
q_{\mathrm{seq}} = F_{\mathrm{mem}}\bigl(\tfrac12+\tfrac12\,O\bigr),
\end{equation}
where $O$ is the fraction of observable reference pairs that the answer orders correctly; the first occurrence of a repeated label binds.
A plan is expanded into action units (finite repetitions and per-object steps) and matched one to one on action, object, goal and required parameters.
With $m$ matched units among $n_r$ reference and $n_p$ predicted units,
\begin{equation}
q_{\mathrm{plan}} = \frac{2m}{n_r+n_p}\bigl(\tfrac12+\tfrac12\,O_{\mathrm{plan}}\bigr),
\label{eq:s2-plan}
\end{equation}
where $O_{\mathrm{plan}}$ is the fraction of reference precedence relations respected among matched units; contradictory pairs earn no order credit.
When a task admits several complete plans, each coherent variant is scored and the best one is kept, so legitimate alternative orders are not penalised and incompatible fragments are not combined.

\subsection{Geometric criteria and their calibration}
\label{sec:s2-geometry}

\begin{figure*}[tp]
\centering
\includegraphics[width=\textwidth]{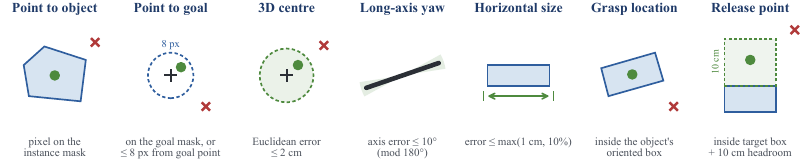}
\caption{\textbf{Binary geometric criteria.} Each geometric answer is scored as usable (\textcolor{aGreen}{dot}) or not (\textcolor{aRed}{cross}) for manipulation. Thresholds are the scorer's; drawings are schematic.}
\label{fig:s2-criteria}
\end{figure*}

Geometric references come from the measured initial poses and oriented boxes of the objects and are checked against the head-camera masks through the public calibration: a reference whose projected box centre falls more than 25 pixels from its mask is rejected.
A question is applicable only if its object has at least 100 visible head-camera pixels; yaw additionally needs an upright object (within $20^\circ$) whose horizontal extent ratio is at least 1.5, and size needs an upright object with a longest horizontal extent of at least 3\,cm.
Each answer is then scored as usable or not (Fig.~\ref{fig:s2-criteria}): pointing must hit the instance mask (goal points may instead lie within 8 pixels of a projected goal point), a centre must lie within 2\,cm, yaw within $10^\circ$ modulo $180^\circ$, size within $\max(1\,\mathrm{cm}, 10\%)$, and a grasp location inside an admissible oriented box.
A release point must lie inside the target box extended 10\,cm upward or inside the task's release region (for \emph{place between references}, a 5\,cm disk around the reference midpoint up to 15\,cm above the table).

\begin{figure}[tbp]
\centering
\includegraphics[width=\columnwidth]{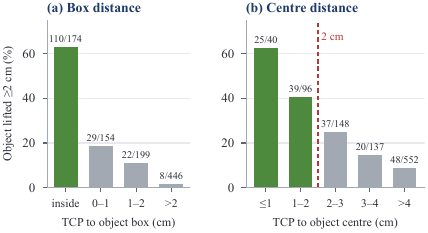}
\caption{\textbf{A grasp needs centimetre precision.} Lift rate of the robot's gripper closures by the distance of the tool-centre point to the nearest object box (a) or to the object centre (b), over the 973 closures followed by $\geq$3\,cm of upward end-effector motion in 254 benchmark episodes. Labels: closures that raised the object $\geq$2\,cm over closures in the bin.}
\label{fig:s2-calibration}
\end{figure}

The 2\,cm centre threshold and the inside-the-box grasp criterion express the precision that a physical grasp requires: an answer is usable only if the gripper, sent to it, could still pick up the object.
The robot's own grasps show how quickly lifting fails as the closure point moves away from the object (Fig.~\ref{fig:s2-calibration}).
Of 1,474 recorded gripper closures, we take the 973 that are followed by at least 3\,cm of upward end-effector motion and call a closure a lift if the object rises at least 2\,cm.
Closing inside the object's box lifts it in 110 of 174 cases (63.2\%), against 8 of 446 (1.8\%) beyond 2\,cm of the box.
By distance to the object centre, the lift rate falls from 62.5\% within 1\,cm and 40.6\% within 1--2\,cm to 25.0\% at 2--3\,cm and 8.7\% beyond 4\,cm, so a centre estimate more than about 2\,cm off rarely supports a grasp.

\subsection{Execution and process probes}
\label{sec:s2-flow}

\begin{figure*}[tp]
\centering
\resizebox{\textwidth}{!}{
\begin{tikzpicture}[font=\scriptsize, >={Stealth[length=4.5pt,width=3.6pt]},
  lab/.style={font=\scriptsize\itshape, text=black!60},
  arr/.style={->, line width=1.0pt, draw=#1}, arr/.default=aBlue,
  inner/.style={card=pBlue, align=center, inner sep=3pt, minimum height=1.15cm, text width=#1}]
\node[panel=pGray, align=center, text width=1.6cm, minimum height=1.45cm] (reset) at (0.95,1.25)
  {\textbf{\textcolor{navy}{Reset once}}\\[2pt]instruction\\[-1pt]+ case layout};
\node[font=\small\bfseries, text=navy, anchor=west] at (0.0,4.15) {ID / V / S / B};
\node[panel=pPurple, align=center, text width=4.3cm, minimum height=1.2cm] (init) at (4.9,3.25)
  {\textbf{\textcolor{navy}{Initial probes}}\\[2pt]perception, 3D geometry, pointing,\\[-1pt]understanding, planning, grasp/place};
\node[panel=pPurple, align=center, text width=5.0cm, minimum height=1.2cm] (proc) at (11.0,3.25)
  {\textbf{\textcolor{navy}{Process probes}} (ID)\\[2pt]branch of the controller's context, tools off\\[-1pt]C2 completed stages $\cdot$ C3 next action};
\node[panel=pBlue, anchor=south west, minimum width=10.7cm, minimum height=2.55cm] (exec) at (2.55,-0.95) {};
\node[font=\small\bfseries, text=navy, anchor=north west, inner sep=4pt] at (exec.north west) {Closed-loop execution from the same scene};
\node[inner=1.95cm] (vlm) at (4.0,0.3) {\textbf{VLM}\\[1pt]selects objects,\\[-1pt]poses, arm, order};
\node[inner=3.35cm] (tools) at (7.65,0.3) {\textbf{Harness $H_0$}\\[1pt]reach $\cdot$ fine $\cdot$ gripper $\cdot$ hold\\[-1pt]geometry $\cdot$ reachability};
\node[inner=1.95cm] (sim) at (11.4,0.3) {\textbf{Simulator}\\[1pt]native controls\\[-1pt]at 25\,Hz};
\draw[arr] (vlm.east) -- (tools.west); \draw[arr] (tools.east) -- (sim.west);
\draw[arr] (sim.south) -- ++(0,-0.42) -| node[pos=0.25, fill=pBlue, inner sep=1.5pt, lab]{RGB (head, two wrists), measured state, tool outcome} (vlm.south);
\node[panel=pYellow, anchor=south, minimum width=2.15cm, minimum height=6.85cm] (score) at (16.05,-2.85) {};
\node[font=\small\bfseries, text=navy, anchor=north] at ([yshift=-4pt]score.north) {Scorer};
\node[card=pYellow, align=center, text width=1.65cm] (q) at (16.05,3.25) {$\boldsymbol Q$\\[1pt]probe scores, private references};
\node[card=pYellow, align=center, text width=1.65cm] (p) at (16.05,0.3) {$\boldsymbol P$, \textbf{SR}\\[1pt]environment success rule};
\draw[arr] (reset.north) |- (init.west);
\draw[arr] (reset.south) |- node[pos=0.75, above, lab]{no reset} (exec.west |- vlm.west);
\draw[arr=aPurple] (init.north) -- ++(0,0.4) -| node[pos=0.25, above, lab]{answers} (q.north);
\draw[arr=aPurple] (proc.east) -- (q.west);
\draw[arr] (exec.east |- p.west) -- node[above, lab]{trajectory} (p.west);
\foreach \x/\l in {9.35/t_1, 11.0/t_2, 12.65/\cdots}{
  \node[circle, draw=aOrange, fill=pCream, line width=0.7pt, inner sep=0.6pt, minimum size=0.42cm, font=\scriptsize] (ck) at (\x,1.6) {$\l$};
  \draw[->, line width=0.8pt, draw=aPurple, dashed] (ck.north) -- (\x,0 |- proc.south);
}
\draw[aRed, line width=0.7pt, dash pattern=on 3pt off 2pt] (2.55,2.12) -- (7.45,2.12);
\node[font=\scriptsize\itshape, text=aRed, fill=white, inner sep=1.5pt] at (4.95,2.12) {no question, answer or reference enters the controller's context};
\node[font=\small\bfseries, text=navy, anchor=west] at (0.0,-1.55) {REC};
\node[panel=pCream, align=center, text width=4.9cm, minimum height=1.0cm] (rep) at (3.55,-2.25) {\textbf{\textcolor{navy}{Replay a recorded failure}}\\[1pt]model observes only\\[-1pt]$\leq$20 turns, stride $\geq$50 steps};
\node[panel=pCream, align=center, text width=4.3cm, minimum height=1.0cm] (take) at (8.75,-2.25) {\textbf{\textcolor{navy}{Takeover at failure endpoint}}\\[1pt]no failure label\\[-1pt]control budget restarts};
\node[panel=pBlue, align=center, text width=2.6cm, minimum height=1.0cm] (exec2) at (12.6,-2.25) {\textbf{\textcolor{navy}{Execution}}\\[1pt]same harness and budgets};
\draw[arr=aOrange] (rep) -- (take); \draw[arr=aOrange] (take) -- (exec2);
\draw[arr] (exec2.east) -| node[pos=0.18, below, lab]{$P$, SR} (p.south);
\end{tikzpicture}}
\caption{\textbf{Information flow of one case.} Initial probes and execution share one reset. The controller receives the instruction, the three RGB views, the measured state and the calibration, never probe content (\textcolor{aRed}{dashed line}). In ID, process probes branch from the controller's own context at checkpoints and return nothing. Recovery replays a recorded failure before the model takes over.}
\label{fig:s2-protocol}
\end{figure*}
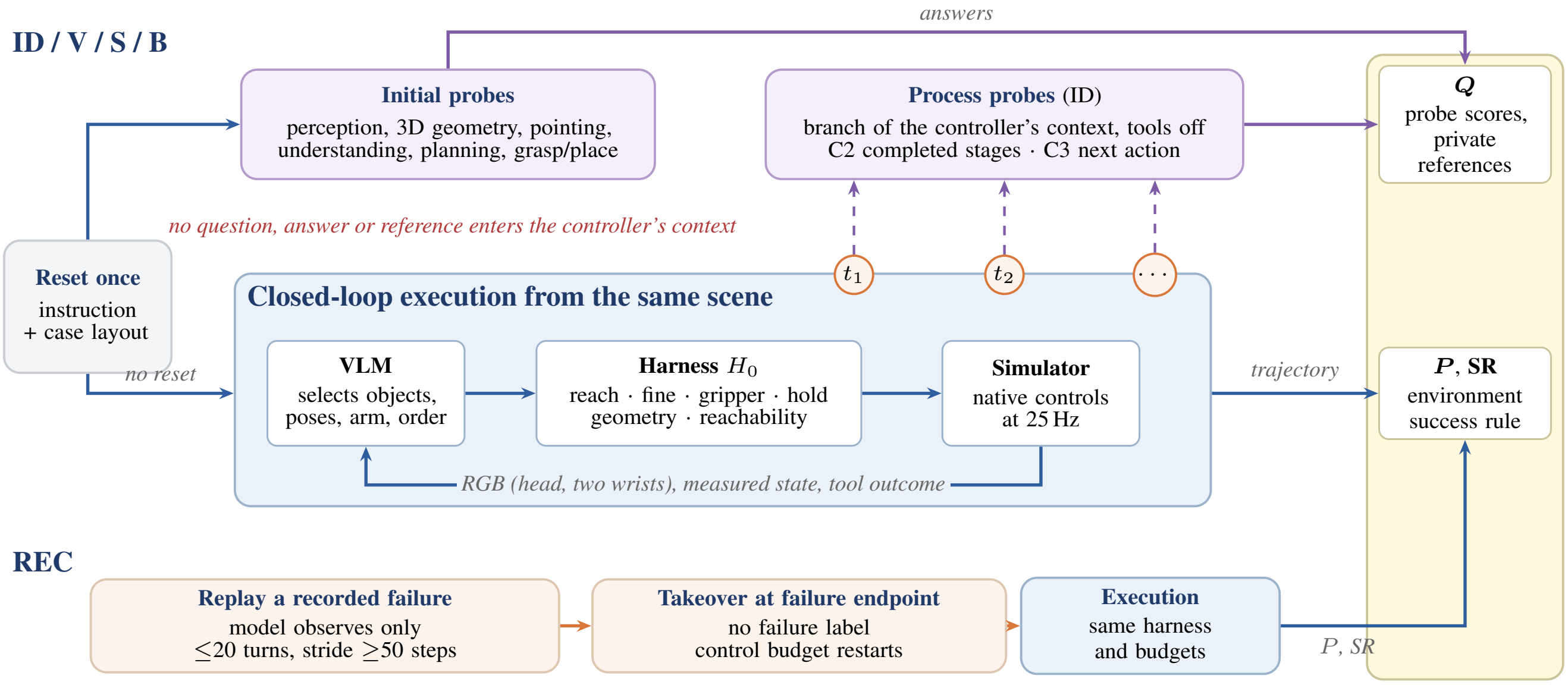

Figure~\ref{fig:s2-protocol} traces one case.
For ID, V, S and B the environment is initialised once, the initial probes are asked on that scene, and the controller starts from it without another reset.
When execution reaches a predefined checkpoint in ID, a branch copies the controller's context up to that point, disables tools and asks the process question; its answer goes only to the scorer.
The checkpoints are the task's stages (for \emph{cover blocks}: each block covered, then each block uncovered), and a checkpoint is bound to the first controller request returned after its physical event, so the question sees only what the controller had seen.
Several events completed within one returned action share one question and copy its score to each of their slots.

The process question asks for (C2) the list of stages reached so far and (C3) one currently valid next action, as one JSON object over the public stage and action catalogue of the scene.
C2 earns credit for the exact set.
For C3, let $s_a$, $o_a$, $p_a$ indicate that the answer matches the skill, the object and the parameters of an admissible reference action $a$; the score is
\begin{equation}
q_{\mathrm{C3}} = \max_{a\in\mathcal L}\; \tfrac13\bigl(s_a + s_a o_a + s_a o_a p_a\bigr),
\end{equation}
where $\mathcal L$ is the set of actions allowed by the reached state, so credit follows the measured state rather than a single expert trajectory.
A format violation zeros both components, and every unreached slot scores 0 (Fig.~\ref{fig:s2-case}b).
Process scores average slots within a case, cases within a task and tasks within the condition.

\subsection{Tools and budgets}
\label{sec:s2-tools}

All models act through the same benchmark harness $H_0$ (Table~\ref{tab:s2-tools}).
The VLM chooses every object, arm, target pose, approach orientation, gripper change and the action order; the harness plans and executes the requested motion and reports what happened.
Each command states its mode, arm, a step ceiling and a one-line reason; omitting the orientation keeps the orientation measured at command start.
Execution ends at native task termination, a controller stop, or exhaustion of a budget; the record keeps the reason, the requests, the elapsed time and every acknowledged control.

\begin{table}[tbp]
\centering\scriptsize
\setlength{\tabcolsep}{3pt}
\caption{\textbf{Benchmark harness $H_0$.} Positions are metres in the environment frame of the calibrated controlled point. Budgets are identical for all models.}
\label{tab:s2-tools}
\begin{tabular}{@{}>{\raggedright\arraybackslash}p{0.27\columnwidth}>{\raggedright\arraybackslash}p{0.68\columnwidth}@{}}
\toprule
Tool & Function and bounds \\
\midrule
\multicolumn{2}{@{}l}{\textit{Physical command} \code{robodojo\_act}}\\
\quad \code{reach} & one planned trajectory to the pose; on planning rejection, straight-line fallback in $\leq$8 segments of $\leq$10\,cm; $\leq$2 corrections to the same pose; converged at 3\,mm and 0.03\,rad held for 2 controls \\
\quad \code{fine} & bounded local move: 1--5 controls, $\leq$5\,cm and $\leq$0.35\,rad from command start \\
\quad \code{gripper} & open or close one gripper while holding the arm, 1--5 controls \\
\quad \code{hold} & hold measured joints and last gripper commands \\
\midrule
\multicolumn{2}{@{}l}{\textit{Non-executing}}\\
\code{goal\_check\_}\allowbreak\code{reachability} & one planner query for a caller-selected pose \\
\code{goal\_preview\_}\allowbreak\code{pose} & draws a caller-specified pose's axes on an archived image \\
\code{geometry\_*} (7) & project, pixel ray, ray--plane intersection, two-view triangulation, axes to quaternion, frame transform, pose errors \\
\midrule
\multicolumn{2}{@{}l}{\textit{Budgets per episode}}\\
\multicolumn{2}{@{}>{\raggedright\arraybackslash}p{0.96\columnwidth}@{}}{200 model requests; 4\,h wall time (quota waits excluded); the task's native control limit (Table~\ref{tab:s1-tasks}); $\leq$200 controls per command; 64 planner calls per episode and 12 per command, shared with reachability queries.} \\
\bottomrule
\end{tabular}
\end{table}

\subsection{Aggregation}
\label{sec:s2-aggregation}

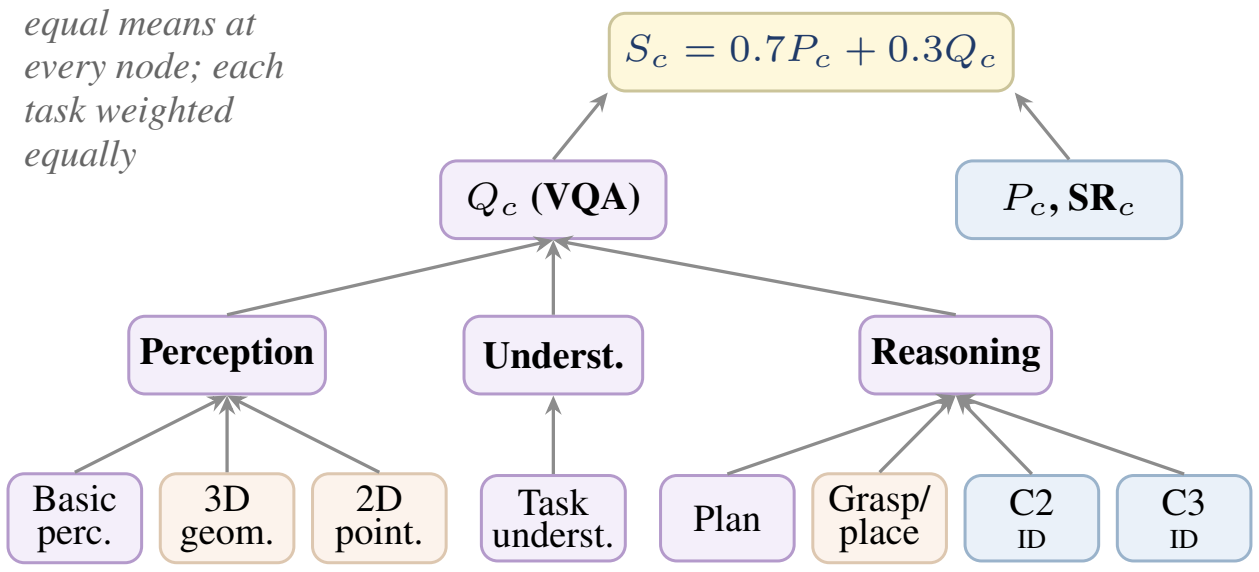
\begin{figure}[tbp]
\centering
\resizebox{\columnwidth}{!}{
\begin{tikzpicture}[font=\scriptsize, >={Stealth[length=3.5pt,width=3pt]},
  leaf/.style={card=#1, fill=#1, inner sep=2pt, minimum height=0.55cm, minimum width=0.86cm, align=center},
  mid/.style={card=#1, fill=#1, inner sep=2pt, minimum height=0.5cm, minimum width=1.15cm, align=center, font=\scriptsize\bfseries},
  arr/.style={->, draw=black!45, line width=0.6pt}]
\node[leaf=pPurple] (a1) at (0,0) {Basic\\[-2pt]perc.};
\node[leaf=pCream] (a5) at (0.98,0) {3D\\[-2pt]geom.};
\node[leaf=pCream] (a6) at (1.96,0) {2D\\[-2pt]point.};
\node[leaf=pPurple] (b) at (3.08,0) {Task\\[-2pt]underst.};
\node[leaf=pPurple] (c1) at (4.2,0) {Plan};
\node[leaf=pCream] (c4) at (5.18,0) {Grasp/\\[-2pt]place};
\node[leaf=pBlue] (c2) at (6.16,0) {C2\\[-2pt]{\tiny ID}};
\node[leaf=pBlue] (c3) at (7.14,0) {C3\\[-2pt]{\tiny ID}};
\node[mid=pPurple] (A) at (0.98,1.05) {Perception};
\node[mid=pPurple] (B) at (3.08,1.05) {Underst.};
\node[mid=pPurple] (C) at (5.67,1.05) {Reasoning};
\foreach \s in {a1,a5,a6} \draw[arr] (\s.north) -- (A.south);
\draw[arr] (b.north) -- (B.south);
\foreach \s in {c1,c4,c2,c3} \draw[arr] (\s.north) -- (C.south);
\node[mid=pPurple, minimum width=1.45cm] (Q) at (3.08,2.05) {$Q_c$ (VQA)};
\foreach \s in {A,B,C} \draw[arr] (\s.north) -- (Q.south);
\node[mid=pBlue, minimum width=1.45cm] (P) at (6.4,2.05) {$P_c$, SR$_c$};
\node[mid=pYellow, minimum width=2.6cm, font=\scriptsize\bfseries, text=navy] (S) at (4.74,3.0) {$S_c=0.7P_c+0.3Q_c$};
\draw[arr] (Q.north) -- (S.south west); \draw[arr] (P.north) -- (S.south east);
\node[font=\scriptsize\itshape, text=black!60, align=left, anchor=west] at (-0.45,2.75) {equal means at\\every node; each\\task weighted\\equally};
\end{tikzpicture}}
\caption{\textbf{From answers to scores.} Questions are averaged within a subgroup, subgroups within a dimension, cases within a task, and tasks equally within a condition. Process probes enter reasoning in ID only.}
\label{fig:s2-aggregation}
\end{figure}

Figure~\ref{fig:s2-aggregation} gives the aggregation.
Initial scores are averaged per question over the task's cases, then within subgroups, then over the applicable subgroups of a dimension; tasks then receive equal weight within each condition, and each dimension keeps its own applicable task set.
Basic perception, 3D geometry and pointing form perception; task understanding stands alone; planning, grasp/place regions and, in ID, the two process judgments form reasoning; $Q_c$ averages the three.
Progress and success are averaged within a task and then over tasks.
The overall score is Eq.~(1) of the main paper.
Every model is evaluated on all 391 cases, and a question without an answer scores 0.

{\tiny
\setlength{\tabcolsep}{2pt}
\renewcommand{\arraystretch}{1.0}
\tablefirsthead{\toprule Group & Rule & Template \\ \midrule}
\tablehead{\multicolumn{3}{@{}l}{\textit{Table \ref*{tab:s2-catalog}, continued}}\\ \toprule Group & Rule & Template \\ \midrule}
\tabletail{\bottomrule}
\tablelasttail{\bottomrule}
\topcaption{\textbf{All 129 task-specific initial-question templates.} BP: basic perception; TU: task understanding; PL: planning; the grey tag gives the subgroup. Rule: exact match, set F1, sequence (membership $\times$ order), units ($T/(N+F)$), tokens (per slot), 2\,cm centre tolerance, or plan scoring (Eq.~\ref{eq:s2-plan}). Names, colours and counts are instantiated per case; a leading ``Based on the provided images'' is omitted.}\label{tab:s2-catalog}
\begin{supertabular}{@{}>{\raggedright\arraybackslash}p{0.17\columnwidth}>{\raggedright\arraybackslash}p{0.06\columnwidth}>{\raggedright\arraybackslash}p{0.71\columnwidth}@{}}
\multicolumn{3}{@{}l}{\textbf{Arrange largest number} (7)}\\
BP\,\textcolor{muted}{attr} & exact & How many digit blocks need to be placed on the pads?\\
BP\,\textcolor{muted}{attr} & set F1 & List the digits of the blocks that need to be placed.\\
BP\,\textcolor{muted}{attr} & exact & What is the common main color of the digit blocks to be arranged?\\
BP\,\textcolor{muted}{relation} & seq. & Head image: list the digits of the digit blocks from left to right.\\
BP\,\textcolor{muted}{position} & 2\,cm & From images, state and calibration, estimate the overall center coordinates $[x,y,z]$ of each digit block in the environment\_origin frame, in meters.\\
TU\,\textcolor{muted}{goal} & seq. & According to the task instruction, give the required left-to-right order of the digits in the final arrangement.\\
PL\,\textcolor{muted}{plan} & plan & Give a complete high-level plan to finish this task.\\
\multicolumn{3}{@{}l}{\textbf{Build tower} (7)}\\
BP\,\textcolor{muted}{attr} & exact & Head image: how many building pieces on the table (excluding the robot and the table) are there?\\
BP\,\textcolor{muted}{attr} & exact & What is the main geometric shape of the green block?\\
BP\,\textcolor{muted}{relation} & exact & Head image: what is the vertical image-plane relation of the longer of the two central boards to the shorter board?\\
BP\,\textcolor{muted}{position} & 2\,cm & From images, state and calibration, estimate the overall center coordinates $[x,y,z]$ of the longer of the two central boards in the head-camera image in the environment\_origin frame, in meters.\\
TU\,\textcolor{muted}{goal} & units & According to the task instruction, which objects in the scene are intended as the materials for the tower?\\
TU\,\textcolor{muted}{constraint} & units & When a board is used as an elevated layer of the tower, where must the support blocks be relative to it?\\
PL\,\textcolor{muted}{plan} & plan & Give a complete high-level plan to finish this task.\\
\multicolumn{3}{@{}l}{\textbf{Classify by language} (5)}\\
BP\,\textcolor{muted}{attr} & exact & How many objects on the table, excluding the baskets, need to be sorted?\\
BP\,\textcolor{muted}{relation} & seq. & Head image: list the colors of the baskets from left to right.\\
BP\,\textcolor{muted}{position} & 2\,cm & From images, state and calibration, estimate the overall center coordinates $[x,y,z]$ of the blue basket in the environment\_origin frame, in meters.\\
TU\,\textcolor{muted}{goal} & units & According to the task instruction, match each object category to its receiving basket, using the object category and the basket color with its current left, middle, or right position in the head-camera image.\\
PL\,\textcolor{muted}{plan} & plan & Give a complete high-level plan to finish this task.\\
\multicolumn{3}{@{}l}{\textbf{Cover blocks} (5)}\\
BP\,\textcolor{muted}{attr} & exact & How many colored blocks on the table are visible?\\
BP\,\textcolor{muted}{relation} & seq. & Head image: list the colors of the blocks from left to right.\\
BP\,\textcolor{muted}{position} & 2\,cm & From images, state and calibration, estimate the overall center coordinates $[x,y,z]$ of the red block in the environment\_origin frame, in meters.\\
TU\,\textcolor{muted}{goal} & seq. & After the blocks are covered without changing their positions, list the head-image positions to uncover in the color order specified by the current task instruction.\\
PL\,\textcolor{muted}{plan} & plan & Give a complete high-level plan to finish this task.\\
\multicolumn{3}{@{}l}{\textbf{Fold clothes} (5)}\\
BP\,\textcolor{muted}{attr} & exact & What is the category or type of the garment spread out on the table?\\
BP\,\textcolor{muted}{attr} & exact & What is the main color of the garment?\\
BP\,\textcolor{muted}{attr} & exact & What is the current folding state of the garment?\\
TU\,\textcolor{muted}{goal} & units & According to the task instruction, what final state should the garment reach?\\
PL\,\textcolor{muted}{plan} & plan & Give a complete high-level plan to finish this task.\\
\multicolumn{3}{@{}l}{\textbf{Hang mugs} (7)}\\
BP\,\textcolor{muted}{attr} & exact & How many mugs on the table are visible?\\
BP\,\textcolor{muted}{attr} & exact & Head image: is a handle visible on the mug with the smallest horizontal distance to the image center among mugs to its left?\\
BP\,\textcolor{muted}{relation} & exact & Head image: what is the horizontal image-plane relation of the purple mug to the mustard-yellow mug?\\
BP\,\textcolor{muted}{position} & 2\,cm & From images, state and calibration, estimate the overall center coordinates $[x,y,z]$ of the mug with the smallest horizontal distance to the head-camera image center among mugs to its left in the environment\_origin frame, in meters.\\
TU\,\textcolor{muted}{goal} & units & According to the task instruction, what final relationship should the mugs have with the rack?\\
TU\,\textcolor{muted}{contact} & exact & To complete hanging a mug, which part or feature of a mug must engage with a rack hook?\\
PL\,\textcolor{muted}{plan} & plan & Give a complete high-level plan to finish this task.\\
\multicolumn{3}{@{}l}{\textbf{Imitate sorting sequence} (5)}\\
BP\,\textcolor{muted}{attr} & exact & Head image: how many objects in the foreground group beside the near basket are there?\\
BP\,\textcolor{muted}{attr} & set F1 & List the distinct object categories present among the foreground group beside the near basket.\\
BP\,\textcolor{muted}{position} & 2\,cm & From images, state and calibration, estimate the overall center coordinates $[x,y,z]$ of the phone in the foreground group in the environment\_origin frame, in meters.\\
TU\,\textcolor{muted}{goal} & units & For each object in the far demonstration group, name the corresponding object in the foreground execution group.\\
PL\,\textcolor{muted}{plan} & plan & Give a complete high-level plan to finish this task.\\
\multicolumn{3}{@{}l}{\textbf{Insert key} (7)}\\
BP\,\textcolor{muted}{attr} & exact & What is the category or type of the small, slender object with a ring-shaped end on the table?\\
BP\,\textcolor{muted}{attr} & exact & What is the current placement state of the key?\\
BP\,\textcolor{muted}{relation} & exact & Head image: what is the horizontal image-plane relation of the key to the base containing the slot?\\
BP\,\textcolor{muted}{position} & 2\,cm & From images, state and calibration, estimate the overall center coordinates $[x,y,z]$ of the key in the environment\_origin frame, in meters.\\
TU\,\textcolor{muted}{goal} & units & According to the task instruction, which object must be inserted, and what is their final target or destination?\\
TU\,\textcolor{muted}{constraint} & exact & According to the task instruction, may the hand that initially picks up the key keep the key through insertion without a handover?\\
PL\,\textcolor{muted}{plan} & plan & Give a complete high-level plan to finish this task.\\
\multicolumn{3}{@{}l}{\textbf{Match \& pick (conveyor)} (3)}\\
BP\,\textcolor{muted}{attr} & exact & Head image: how many candidate objects to be picked on the conveyor are visible?\\
TU\,\textcolor{muted}{goal} & exact & According to the task instruction, which arriving object should be picked when it appears again?\\
PL\,\textcolor{muted}{plan} & plan & Give a complete high-level plan to finish this task.\\
\multicolumn{3}{@{}l}{\textbf{Pack mixed objects} (6)}\\
BP\,\textcolor{muted}{attr} & exact & What is the current opening state of the box?\\
BP\,\textcolor{muted}{attr} & exact & What is the main color of the box?\\
BP\,\textcolor{muted}{position} & 2\,cm & From images, state and calibration, estimate the overall center coordinates $[x,y,z]$ of the box in the environment\_origin frame, in meters.\\
TU\,\textcolor{muted}{goal} & exact & According to the task instruction, where should the objects be placed?\\
PL\,\textcolor{muted}{plan} & plan & Give a complete high-level plan to finish this task.\\
TU\,\textcolor{muted}{constraint} & seq. & According to the current task instruction, list the object letters in their required packing order.\\
\multicolumn{3}{@{}l}{\textbf{Play stacking toy} (7)}\\
BP\,\textcolor{muted}{attr} & exact & How many movable stacking-toy pieces on the table, excluding the peg base are visible?\\
BP\,\textcolor{muted}{attr} & set F1 & List the distinct outer shapes present among the movable toy pieces.\\
BP\,\textcolor{muted}{relation} & exact & Head image: what is the vertical image-plane relation of the leftmost visible circular toy piece to the peg base?\\
BP\,\textcolor{muted}{position} & 2\,cm & From images, state and calibration, estimate the overall center coordinates $[x,y,z]$ of the leftmost visible circular toy piece in the head-camera image in the environment\_origin frame, in meters.\\
TU\,\textcolor{muted}{goal} & units & According to the task instruction, which pieces must be placed, and what is their final target or destination?\\
TU\,\textcolor{muted}{contact} & exact & To complete placing a toy piece, which part or feature of a toy piece must align with a peg?\\
PL\,\textcolor{muted}{plan} & plan & Give a complete high-level plan to finish this task.\\
\multicolumn{3}{@{}l}{\textbf{Pour liquid into cup} (6)}\\
BP\,\textcolor{muted}{attr} & exact & Describe the initial pose of the bottle.\\
BP\,\textcolor{muted}{relation} & exact & Head image: describe the position of the bottle relative to the cup.\\
BP\,\textcolor{muted}{position} & 2\,cm & From images, state and calibration, estimate the overall center coordinates $[x,y,z]$ of the bottle and the cup in the environment\_origin frame, in meters.\\
TU\,\textcolor{muted}{goal} & units & According to the task instruction, identify the source and receiver for this transfer, using their current positions in the head-camera image.\\
TU\,\textcolor{muted}{contact} & units & Describe where the outflow should enter the cup and what should be corrected if it would miss that region.\\
PL\,\textcolor{muted}{plan} & plan & Give a complete high-level plan to finish this task.\\
\multicolumn{3}{@{}l}{\textbf{Press by number} (5)}\\
BP\,\textcolor{muted}{attr} & units & Head image: list the numbers of the number cards from left to right.\\
BP\,\textcolor{muted}{relation} & exact & Head image: what is the horizontal image-plane relation of the blue button to the other buttons?\\
BP\,\textcolor{muted}{position} & 2\,cm & From images, state and calibration, estimate the overall center coordinates $[x,y,z]$ of the left number card in the environment\_origin frame, in meters.\\
TU\,\textcolor{muted}{goal} & units & According to the task instruction, how many times must each red button be pressed, and what is the blue button for?\\
PL\,\textcolor{muted}{plan} & plan & Give a complete high-level plan to finish this task.\\
\multicolumn{3}{@{}l}{\textbf{Push T} (4)}\\
BP\,\textcolor{muted}{relation} & units & Head image: describe the position of the movable T block relative to the gray T pad and whether their outlines currently coincide.\\
BP\,\textcolor{muted}{position} & 2\,cm & From images, state and calibration, estimate the overall center coordinates $[x,y,z]$ of the movable T block and the gray T pad in the environment\_origin frame, in meters.\\
TU\,\textcolor{muted}{goal} & units & According to the task instruction, describe the required final relation between the movable T block and the gray T pad, including the permitted way of moving the movable T block.\\
PL\,\textcolor{muted}{plan} & plan & Give a complete high-level plan to finish this task.\\
\multicolumn{3}{@{}l}{\textbf{Solve equation} (4)}\\
BP\,\textcolor{muted}{attr} & tokens & Read the equation on the pads, using ? for the empty position.\\
BP\,\textcolor{muted}{position} & 2\,cm & From images, state and calibration, estimate the overall center coordinates $[x,y,z]$ of the empty pad in the equation row in the environment\_origin frame, in meters.\\
TU\,\textcolor{muted}{goal} & exact & What number or arithmetic operator would make the displayed equation correct?\\
PL\,\textcolor{muted}{plan} & plan & Give a complete high-level plan to finish this task.\\
\multicolumn{3}{@{}l}{\textbf{Stack bowls} (5)}\\
BP\,\textcolor{muted}{attr} & exact & How many bowls on the table are there?\\
BP\,\textcolor{muted}{attr} & exact & What is the common main color of the bowls’ interiors?\\
BP\,\textcolor{muted}{position} & 2\,cm & From images, state and calibration, estimate the overall center coordinates $[x,y,z]$ of each bowl in the environment\_origin frame, in meters.\\
TU\,\textcolor{muted}{goal} & units & According to the task instruction, what final relationship should a moved bowl have with the other bowls?\\
PL\,\textcolor{muted}{plan} & plan & Give a complete high-level plan to finish this task.\\
\multicolumn{3}{@{}l}{\textbf{Store tools in toolbox} (6)}\\
BP\,\textcolor{muted}{attr} & set F1 & List the distinct tool kinds present among the tools outside the toolbox.\\
BP\,\textcolor{muted}{relation} & units & Head image: describe the position of the hammer and the pliers relative to the toolbox.\\
BP\,\textcolor{muted}{position} & 2\,cm & From images, state and calibration, estimate the overall center coordinates $[x,y,z]$ of the hammer and the pliers in the environment\_origin frame, in meters.\\
TU\,\textcolor{muted}{goal} & units & According to the task instruction, what determines correct placement for each tool in the toolbox?\\
TU\,\textcolor{muted}{constraint} & units & According to the task instruction, when should resetting the robot arm occur relative to the task’s other actions?\\
PL\,\textcolor{muted}{plan} & plan & Give a complete high-level plan to finish this task.\\
\multicolumn{3}{@{}l}{\textbf{\newtask{Clear keyboard, close laptop}} (5)}\\
BP\,\textcolor{muted}{attr} & exact & How many movable objects are on the laptop keyboard?\\
BP\,\textcolor{muted}{relation} & exact & In the head-camera image, is the mouse mat to the left or right of the laptop?\\
TU\,\textcolor{muted}{goal} & exact & According to the task instruction, where must every keyboard object be placed?\\
TU\,\textcolor{muted}{constraint} & exact & May the lid be closed before every keyboard object has been released and remained stable on the mouse mat for the required duration?\\
PL\,\textcolor{muted}{plan} & plan & Give a complete high-level plan to finish this task. Include the stopping condition and the required hold, release, preservation, or ordering constraints stated in the instruction.\\
\multicolumn{3}{@{}l}{\textbf{\newtask{Find category outlier}} (5)}\\
BP\,\textcolor{muted}{attr} & set F1 & List the categories of the three tabletop candidate objects, retaining duplicates.\\
BP\,\textcolor{muted}{attr} & exact & Which object category occurs only once among the tabletop candidates?\\
TU\,\textcolor{muted}{goal} & exact & According to the task instruction, which category of object must be lifted?\\
TU\,\textcolor{muted}{constraint} & exact & At completion, may either of the other two objects be more than 2 cm from its initial position?\\
PL\,\textcolor{muted}{plan} & plan & Give a complete high-level plan to finish this task. Include the stopping condition and the required hold, release, preservation, or ordering constraints stated in the instruction.\\
\multicolumn{3}{@{}l}{\textbf{\newtask{Hold button until cue}} (5)}\\
BP\,\textcolor{muted}{attr} & exact & Identify the tool available to press the button.\\
BP\,\textcolor{muted}{attr} & exact & What is the current button color?\\
TU\,\textcolor{muted}{contact} & exact & According to the task instruction, which part of the tool must contact the button?\\
TU\,\textcolor{muted}{constraint} & exact & What observable event tells the robot to release the button?\\
PL\,\textcolor{muted}{plan} & plan & Give a complete high-level plan to finish this task. Include the stopping condition and the required hold, release, preservation, or ordering constraints stated in the instruction.\\
\multicolumn{3}{@{}l}{\textbf{\newtask{Hold water mug}} (5)}\\
BP\,\textcolor{muted}{attr} & exact & Identify the container holding the liquid.\\
BP\,\textcolor{muted}{attr} & exact & Is the liquid container upright or tilted?\\
TU\,\textcolor{muted}{constraint} & exact & For how many seconds must the lifted mug remain at the requested height? Return the number of seconds.\\
TU\,\textcolor{muted}{constraint} & exact & According to the task instruction, should the main water volume be poured out of the mug?\\
PL\,\textcolor{muted}{plan} & plan & Give a complete high-level plan to finish this task. Include the stopping condition and the required hold, release, preservation, or ordering constraints stated in the instruction.\\
\multicolumn{3}{@{}l}{\textbf{\newtask{Mirror pair layout}} (5)}\\
BP\,\textcolor{muted}{attr} & exact & How many short wooden boards are on the table, excluding the long board and the compact blocks?\\
BP\,\textcolor{muted}{attr} & exact & Identify the longest, narrow tabletop object.\\
TU\,\textcolor{muted}{goal} & exact & What geometric relationship must the loose pair have to the reference pair across the long board?\\
TU\,\textcolor{muted}{constraint} & exact & Does the task instruction permit either loose object to be placed first?\\
PL\,\textcolor{muted}{plan} & plan & Give a complete high-level plan to finish this task. Include the stopping condition and the required hold, release, preservation, or ordering constraints stated in the instruction.\\
\multicolumn{3}{@{}l}{\textbf{\newtask{Place between references}} (5)}\\
BP\,\textcolor{muted}{attr} & set F1 & List the categories of the two tabletop objects other than the human- or character-shaped object.\\
BP\,\textcolor{muted}{attr} & exact & What is the category of the human- or character-shaped tabletop object?\\
TU\,\textcolor{muted}{goal} & exact & According to the task instruction, what relative region on the table is the destination?\\
TU\,\textcolor{muted}{constraint} & exact & May the figurine be placed inside the bowl?\\
PL\,\textcolor{muted}{plan} & plan & Give a complete high-level plan to finish this task. Include the stopping condition and the required hold, release, preservation, or ordering constraints stated in the instruction.\\
\multicolumn{3}{@{}l}{\textbf{\newtask{Set button colors}} (5)}\\
BP\,\textcolor{muted}{attr} & exact & How many buttons are present?\\
BP\,\textcolor{muted}{relation} & seq. & Head image: list the current button colors from left to right.\\
TU\,\textcolor{muted}{goal} & seq. & According to the current instruction, list the requested button colors from left to right.\\
TU\,\textcolor{muted}{constraint} & exact & Must the button be released between two color-changing presses?\\
PL\,\textcolor{muted}{plan} & plan & Give a complete high-level plan to finish this task. Include the stopping condition and the required hold, release, preservation, or ordering constraints stated in the instruction.\\
\end{supertabular}
}

\section{Agentic Evaluator Implementation}
\label{sec:s3}

\begin{figure*}[tp]
\centering
\resizebox{\textwidth}{!}{
\begin{tikzpicture}[font=\scriptsize, >={Stealth[length=4.5pt,width=3.6pt]},
  txt/.style={align=left, font=\scriptsize, text width=#1, inner sep=0pt, anchor=north west},
  chip/.style={chipw=#1, anchor=north west},
  ttl/.style={ptitle, anchor=north west},
  stepbox/.style={card=pGreen, font=\scriptsize, align=left, text width=2.75cm, inner sep=3pt, anchor=north west},
  arr/.style={->, line width=1.0pt, draw=#1},
  arr/.default=aBlue]
\node[ttl] (a0) at (0,0) {Archive $\mathcal A_{k-1}$};
\node[txt=3.0cm] (a1) at (0,-0.45) {\textbf{Benchmark record} of each executor: 24 tasks $\times$ ID/V/S/B/REC; probe questions, answers and scores; episode outcomes.};
\node[txt=3.0cm] (a2) at ([yshift=-5pt]a1.south west) {\textbf{Each evaluated version}: package, parent, design note, validation report, case list, scores.};
\node[txt=3.0cm] (a3) at ([yshift=-5pt]a2.south west) {\textbf{Each episode}: evidence packet (outcome; every command with reason and measured pose; notes), frames, diagnosis, plugin log.};
\node[txt=3.0cm] (a4) at ([yshift=-5pt]a3.south west) {Regressions are kept; trial snapshots stay apart from evaluated versions.};
\node[ttl] (d0) at (3.95,0) {Doctor: diagnose};
\node[txt=3.6cm] (d1) at (3.95,-0.45) {One episode at a time: reconstruct what the executor \emph{believed}, what it \emph{decided} and what \emph{physically happened}; test hypotheses until perception, understanding, planning, control, recovery and budget problems separate.};
\node[chip=pPink] (dc1) at ([yshift=-5pt]d1.south west) {view\_frame};
\node[chip=pPink] (dc2) at ([xshift=2pt]dc1.north east) {read\_truth};
\node[chip=pPink] (dc3) at ([xshift=2pt]dc2.north east) {ask\_executor};
\node[txt=3.6cm] (d2) at ([yshift=-5pt]dc1.south west) {\textbf{Output}: causes with role (root, contributing, consequence), location (model, harness, both, environment) and cited evidence; causal narrative; local or structural harness implications; capability ratings 0--3.};
\node[ttl] (e0) at (8.6,0) {Engineer: revise};
\node[txt=4.1cm] (e1) at (8.6,-0.45) {Reads the diagnoses and statistics of all three executors, selects a parent $H_{p_k}$, writes a design note and then the candidate $\widetilde H_k$ as a plugin.};
\node[chip=pGreen] (ec1) at ([yshift=-5pt]e1.south west) {read / grep};
\node[chip=pGreen] (ec2) at ([xshift=2pt]ec1.north east) {view\_observation};
\node[chip=pGreen] (ec3) at ([xshift=2pt]ec2.north east) {test\_python};
\node[chip=pGreen] (ec4) at ([yshift=-2.5pt]ec1.south west) {copy\_parent};
\node[chip=pGreen] (ec5) at ([xshift=2pt]ec4.north east) {ask\_executor};
\node[chip=pGreen] (ec6) at ([xshift=2pt]ec5.north east) {read\_truth};
\node[chip=pGreen] (ec7) at ([yshift=-2.5pt]ec4.south west) {trial episodes};
\node[chip=pGreen] (ec8) at ([xshift=2pt]ec7.north east) {check\_candidate};
\node[txt=4.1cm] (e2) at ([yshift=-5pt]ec7.south west) {\textbf{Design note}: diagnosis, bottleneck, scope, change, expected effect, how to verify.\\[2pt]\textbf{Package}: \texttt{plugin.py}, helper modules, read-only assets ($\leq$2\,MB).};
\node[ttl] (t0) at (13.65,0) {Tester: validate};
\node[stepbox] (t1) at (13.65,-0.45) {\textbf{Static guard}: package layout, forbidden access patterns, asset size};
\node[stepbox] (t2) at ([yshift=-7pt]t1.south west) {\textbf{Offline check}: hooks and tool examples on recorded observations; physical calls collected, never sent};
\node[stepbox] (t3) at ([yshift=-7pt]t2.south west) {\textbf{Live smoke}: one known case, 25 requests, 1\,h; installation, normal end, plugin errors};
\draw[arr=aGreen, line width=0.7pt] (t1) -- (t2); \draw[arr=aGreen, line width=0.7pt] (t2) -- (t3);
\begin{scope}[on background layer]
\coordinate (bot) at (0,-5.05);
\node[panel=pCream, inner sep=6pt, fit=(a0)(a1)(a2)(a3)(a4)(bot)] (arch) {};
\node[panel=pPink, inner sep=6pt, fit=(d0)(d1)(dc3)(d2)(d2.west|-bot)] (doc) {};
\node[panel=pGreen, inner sep=6pt, fit=(e0)(e1)(ec3)(e2)(e2.west|-bot)] (eng) {};
\node[panel=pGreen, inner sep=6pt, fit=(t0)(t1)(t2)(t3)(t3.west|-bot)] (test) {};
\end{scope}
\draw[arr=aOrange] (arch.east |- 0,-1.45) -- (doc.west |- 0,-1.45);
\draw[arr=aGreen] (doc.east |- 0,-1.45) -- node[above, font=\scriptsize, inner sep=1.5pt]{$d_k$} (eng.west |- 0,-1.45);
\draw[arr=aGreen] (eng.east |- 0,-1.45) -- node[above, font=\scriptsize, inner sep=1.5pt]{$\widetilde H_k$} (test.west |- 0,-1.45);
\draw[->, line width=0.9pt, draw=aGreen, dashed] ([xshift=-0.7cm]test.south) -- ++(0,-0.3) -| node[pos=0.25, below, font=\scriptsize\itshape, text=aGreen]{failure report $\rightarrow$ repair} (eng.south);
\path (arch.south) ++(0,-0.95) coordinate (bnd);
\path (bnd) ++(0,-1.2) coordinate (row);
\node[card=pGreen, fill=pGreen, minimum height=0.9cm, align=center, anchor=east, font=\small\bfseries, text=navy] (hk) at (test.east |- row) {Frozen $H_k$};
\node[card=pBlue, fill=pBlue, align=center, minimum height=0.9cm, text width=6.4cm, left=0.7cm of hk] (run) {Fixed executors \textcolor{solc}{\textbf{Sol}}, \textcolor{dsc}{\textbf{DeepSeek}} and \textcolor{mmc}{\textbf{MiniMax}} each run the same 100 cases with the same budgets, simulator and scorer};
\node[card=pCream, fill=pCream, align=center, minimum height=0.9cm, text width=3.4cm, left=0.7cm of run] (rec) {Round record $\mathcal R_k$: traces, scores, package, parent, note};
\draw[arr=aGreen] ([xshift=0.7cm]test.south) -- node[pos=0.3, left, font=\scriptsize\itshape, text=aGreen]{release} ([xshift=0.7cm]test.south |- hk.north);
\draw[arr] (hk.west) -- (run.east);
\draw[arr=aOrange] (run.west) -- (rec.east);
\draw[arr=aOrange] (rec.west) -| node[pos=0.62, right, font=\scriptsize\itshape, text=aOrange]{archive} ([xshift=-0.6cm]arch.south);
\node[font=\scriptsize, anchor=north] at (rec.south) {$\mathcal A_k=\mathcal A_{k-1}\cup\{\mathcal R_k\}$};
\draw[black!45, line width=0.7pt, dash pattern=on 4pt off 2.5pt] ([xshift=0.45cm]arch.west |- bnd) -- (test.east |- bnd);
\node[font=\scriptsize\itshape, text=black!65, inner sep=2pt, anchor=south west] at ([yshift=1pt]doc.west |- bnd) {above: between rounds, simulator truth readable for diagnosis};
\node[font=\scriptsize\itshape, text=black!65, inner sep=2pt, anchor=north west] at ([yshift=-1pt]doc.west |- bnd) {below: inside scored episodes, the harness sees public observations only and the executor chooses every target};
\end{tikzpicture}}
\caption{\textbf{The evaluator between two rounds.} The Doctor diagnoses archived episodes with three investigation tools, the Engineer turns diagnoses into a design note and a plugin candidate, and the Tester's three checks gate formal evaluation; failures return for repair. The frozen version is run by all three fixed executors on the same 100 cases, and the resulting round record enters the archive. Simulator truth is readable only above the dashed line.}
\label{fig:s3-loop}
\end{figure*}
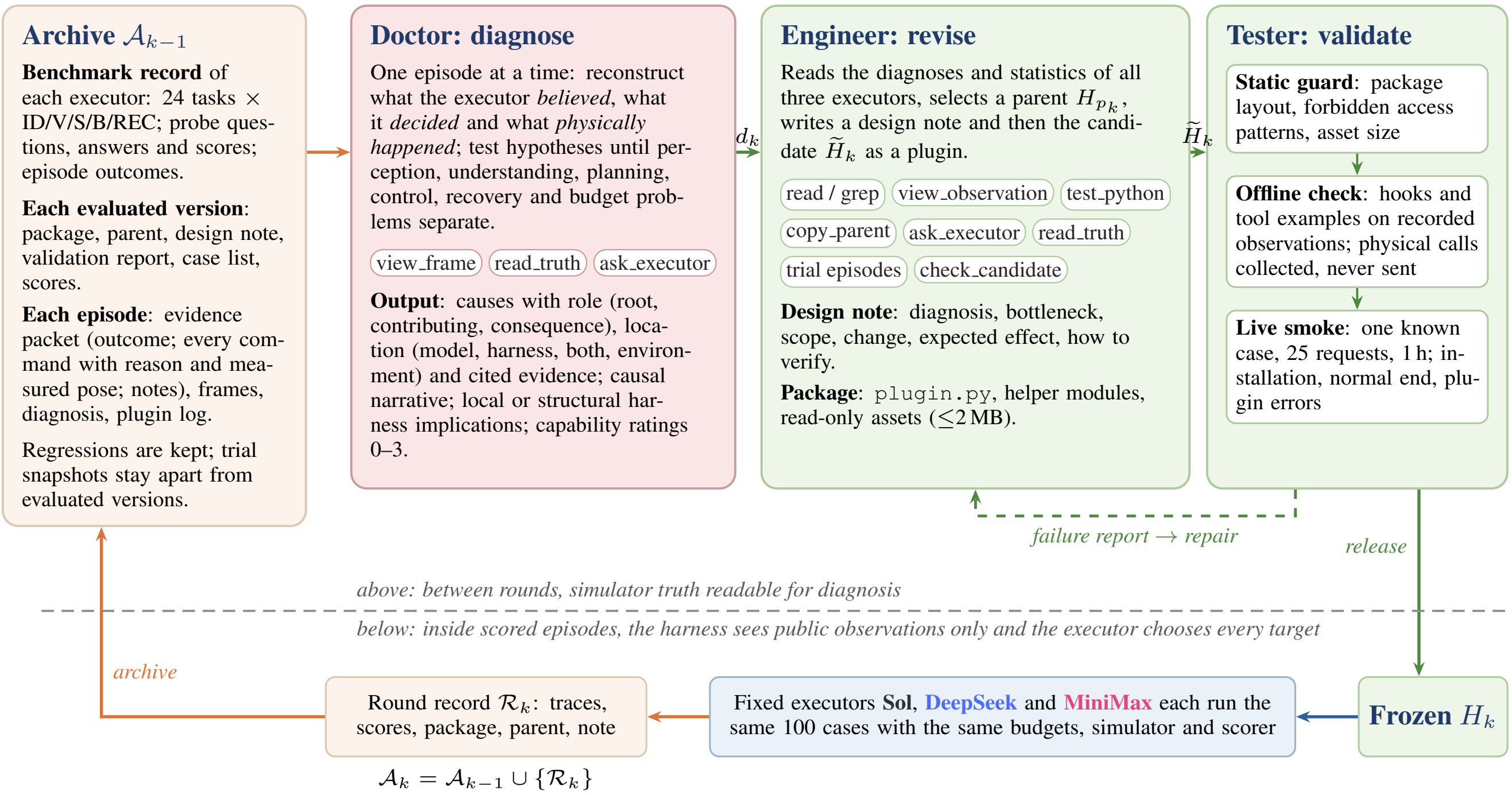

The evaluator is a coding agent (GPT-6 Astra at \emph{max} effort) that works between rounds and never acts inside a scored episode (Fig.~\ref{fig:s3-loop}).
This section specifies what it reads (\sref{sec:s3-evidence}), how it diagnoses (\sref{sec:s3-diagnosis}), what a harness candidate may change (\sref{sec:s3-plugin}) and how a candidate becomes an evaluated version (\sref{sec:s3-validation}).
The changes made in each round and their effects are reported in \sref{sec:s5}.

\subsection{Evidence and archive}
\label{sec:s3-evidence}

\paragraph{Benchmark records.}
For each executor the archive holds its complete benchmark record: the 24 tasks under ID, V, S, B and REC, every initial and process question with the executor's answer and score, and every episode outcome.
These records locate capability gaps, such as accurate pointing with poor 3D localization, before any trajectory is opened.
Refinement episodes themselves start directly with control and ask no probes, so scores of different rounds compare directly.

\paragraph{Evidence packets.}
Each archived episode is summarised in a packet that joins the case (task, condition, instruction) to its outcome (status, end reason, native progress, controls, planner calls, model requests, time) and to every robot command: its index, start and end tick, arm, mode, requested target and gripper state, executed controls, stop reason, measured pose and the executor's stated reason.
The packet adds the executor's own episode notes and, when a plugin ran, its tool calls, sub-calls and errors.
Its visual part holds the first frame, frames after gripper changes (uniformly subsampled beyond eight) and the last frame; further frames are fetched on demand by native tick or observation index from any camera.

\paragraph{Archive organisation.}
Every evaluated version keeps its package, parent, design note, validation report, case list and scores, together with the diagnoses, traces, notes and plugin logs of its episodes; summaries name the best version overall and per task.
Regressions are kept, so a later round can revisit an earlier design or study why a change failed.
Trial snapshots created while developing a candidate carry separate identifiers and are never scored as versions.

\subsection{Diagnosis}
\label{sec:s3-diagnosis}

The Doctor diagnoses one episode at a time with the instruction excerpted below, three tools and the evidence packet.
\code{view\_frame} returns a recorded frame (head, either wrist, or all three) at a native tick.
\code{read\_truth} reads the episode's simulator-side files (initial scene, native case, goal plans, robot state) to compare beliefs with physical facts.
\code{ask\_executor} asks the fixed executor, at the same reasoning effort, a perception, planning or next-action question on chosen recorded images, with no harness, the benchmark harness, an archived version or the current candidate; returned tool calls are recorded and never executed.

\begin{promptbox}{Diagnosis instruction (excerpt)}
Your job: understand this episode as an engineer debugging a system, not as a labeller. Reconstruct how the episode developed and why it ended this way: what the agent believed (its stated reasons and notes), what it decided, and what physically happened (executor results, measured end-effector, frames, native progress). Form hypotheses and test them [\dots] until you can tell perception, understanding, planning, control, recovery and budget problems apart. [\dots] Do not invent facts; cite action numbers (\#NNN), ticks and quotes. The scorer outcome is authoritative for success and progress.
\end{promptbox}

\begin{figure*}[tp]
\centering
\includegraphics[width=\textwidth]{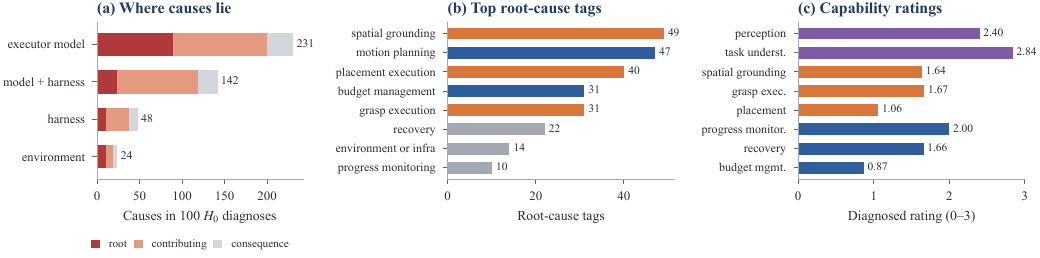}
\caption{\textbf{What the diagnosis of $H_0$ found.} Aggregates over the 100 structured diagnoses of the baseline episodes. (a) Causes by location and role. (b) The eight most frequent root-cause tags. (c) Mean capability ratings (0--3).}
\label{fig:s5-diagnosis}
\end{figure*}

The diagnosis is one structured record (Table~\ref{tab:s3-diagnosis}).
Several interacting causes are allowed, each with a role, a location and its evidence, so a budget exhaustion caused by repeated imprecise grasps is recorded as a consequence of a spatial-grounding root cause rather than as a separate failure.
Capability ratings organise the diagnosis; they never replace benchmark scores.
Per-round statistics over these records (cause locations, root-cause tags, end reasons, ratings) are archived next to the episode records; Fig.~\ref{fig:s5-diagnosis} shows them for $H_0$.

\begin{table}[tbp]
\centering\scriptsize
\setlength{\tabcolsep}{3pt}
\caption{\textbf{Fields of a diagnosis record.}}
\label{tab:s3-diagnosis}
\begin{tabular}{@{}>{\raggedright\arraybackslash}p{0.27\columnwidth}>{\raggedright\arraybackslash}p{0.68\columnwidth}@{}}
\toprule
Field & Content \\
\midrule
causes[] & description; role $\in$ \{root, contributing, consequence\}; location $\in$ \{model, harness, both, environment\}; evidence (action numbers, ticks, quotes); confidence; optional tags \\
narrative & how beliefs, decisions and physical events led to the end \\
checks & hypotheses tested and tool calls used \\
harness implications & what a harness could change, scoped local or structural, and what it cannot \\
capability ratings & 0--3 for perception, task understanding, spatial grounding, grasp execution, placement, progress monitoring, recovery, budget management; null if unobserved \\
open questions & what the evidence does not settle \\
\bottomrule
\end{tabular}
\end{table}

\paragraph{Revision.}
The Engineer reads the diagnoses of all three executors together with the per-round statistics and writes a design note before any code: diagnosis, bottleneck, scope, change, expected effect and how to verify.
Its tools cover the archive (list, read, grep), recorded frames and observations, a sandbox that runs prototype code on an archived observation, copying an archived parent, editing the candidate, the offline check, live trial episodes and batches on known cases, \code{ask\_executor} and \code{read\_truth}.
Each design note links the change to the traces that motivated it and names the behaviour to check in the next round; the notes of all five rounds are summarised in Table~\ref{tab:s5-chain}.

\subsection{Plugin interface and runtime boundaries}
\label{sec:s3-plugin}

\begin{figure*}[tp]
\centering
\resizebox{\textwidth}{!}{
\begin{tikzpicture}[font=\scriptsize, >={Stealth[length=4.5pt,width=3.6pt]},
  hook/.style={card=pGreen, fill=pGreen, align=center, inner sep=3pt, minimum height=1.25cm, text width=#1},
  core/.style={card=#1, fill=#1, align=center, inner sep=3pt, minimum height=1.25cm},
  arr/.style={->, line width=1.0pt, draw=#1}, arr/.default=aBlue]
\node[hook=2.3cm] (start) at (-0.2,0) {\code{on\_start}\\[1pt]once per episode; may plan via a sub-call, no motion};
\node[hook=2.15cm] (before) at (2.75,0) {\code{before\_model}\\[1pt]edit the projected messages of this request};
\node[core=pBlue, text width=1.75cm] (model) at (5.35,0) {\textbf{\textcolor{navy}{Executor}}\\[1pt]same model; replies with tool calls};
\node[hook=2.45cm] (after) at (8.05,0) {\code{after\_model}\\[1pt]edit text, drop or veto calls; never add or rewrite physical calls};
\node[core=pCream, text width=2.45cm] (tool) at (11.0,0) {\textbf{\textcolor{navy}{Tool handler}}\\[1pt]\code{ctx.act}: $\leq$24 executor commands; shared budgets};
\node[hook=2.0cm] (aftert) at (13.85,0) {\code{after\_tool}\\[1pt]process the result and feedback};
\draw[arr=aGreen] (start) -- (before); \draw[arr=aGreen] (before) -- (model); \draw[arr] (model) -- (after);
\draw[arr=aOrange] (after) -- (tool); \draw[arr=aOrange] (tool) -- (aftert);
\draw[arr] (aftert.north) -- ++(0,0.38) -| node[pos=0.25, above, font=\scriptsize\itshape, text=black!60]{next request, until success, budget exhaustion or stop} (before.north);
\node[panel=pGray, align=left, text width=15.55cm, anchor=north west, inner sep=5pt] at ([yshift=-0.35cm]start.south west) {%
\textbf{\textcolor{navy}{Interface.}} The hooks \code{prompt} (full system prompt) and \code{tools} / \code{base\_tools} (add tools, replace a base tool, hide or re-describe base tools) define what the executor sees; the four hooks above run inside the episode.\\[2pt]
\textbf{\textcolor{navy}{Plugin context.}} The three RGB images, public calibration and table plane, measured robot state, the instruction, previous executor feedback and remaining budgets; episode-scoped memory; a sandbox for numerical and image code; geometry helpers; sub-calls to the executor's own model, counted against its request budget.\\[2pt]
\textbf{\textcolor{navy}{Excluded.}} Simulator state, private files, scores, other episodes, and file, process or network access.};
\end{tikzpicture}}
\caption{\textbf{What a harness candidate can change inside an episode.} A candidate is a \code{Plugin} class over the fixed runtime. Hooks (\textcolor{aGreen}{green}) edit prompts, tools, context and feedback; robot motion happens only inside a tool the executor called, through the shared executor and its budgets (tool handler).}
\label{fig:s3-plugin}
\end{figure*}

A candidate package is a \code{Plugin} class in \code{plugin.py} with optional helper modules and read-only assets (Fig.~\ref{fig:s3-plugin}).
It can replace the system prompt, add tools or replace base tools, hide or re-describe base tools, maintain episode memory, and process observations and feedback.
A new tool declares its schema, a handler, whether it is physical, and examples that the offline check executes.
Table~\ref{tab:s3-boundary} lists what each party may read and do.
The rules are enforced in code: motion is possible only through \code{ctx.act} while a tool called by the executor is running, at most 24 executor commands per call, and each command consumes the shared control budget; a runtime guard compares the physical calls before and after \code{after\_model} and rejects any added or rewritten call as a rule violation.
A tool may expand an executor-chosen target into a macro, but no code may choose the task's objects, destinations or order on its own.

\begin{table}[tbp]
\centering\scriptsize
\setlength{\tabcolsep}{2.4pt}
\caption{\textbf{Information and action boundaries.} E: evaluator between rounds; P: harness plugin inside a scored episode; X: executor.}
\label{tab:s3-boundary}
\begin{tabular}{@{}>{\raggedright\arraybackslash}p{0.66\columnwidth}ccc@{}}
\toprule
 & E & P & X \\
\midrule
Public observations: RGB, calibration, measured state, feedback & \cmark & \cmark & \cmark \\
Instruction and the executor's own outputs & \cmark & \cmark & \cmark \\
Archived episodes of earlier rounds and benchmark records & \cmark & \xmark & \xmark \\
Simulator truth of archived episodes & \cmark & \xmark & \xmark \\
Simulator state, scores or other episodes during a scored episode & \xmark & \xmark & \xmark \\
Scene facts specific to evaluation cases in the package & -- & \xmark & -- \\
\midrule
Choose objects, destinations, arm and order & \xmark & \xmark & \cmark \\
Move the robot & \xmark & \cmark$^{a}$ & \cmark \\
Veto an executor call with feedback & \xmark & \cmark & -- \\
Add or rewrite a physical call & \xmark & \xmark & -- \\
Extra model calls & \cmark & \cmark$^{b}$ & -- \\
\bottomrule
\end{tabular}
\par\vspace{1pt}{\scriptsize $^{a}$only inside a tool the executor called, through the shared executor; $^{b}$to the executor's own model, counted against its 200-request budget.}
\end{table}

The executor model, simulator, budgets, termination rules and scorer stay fixed across rounds: 200 model requests, 4\,h, the task's native control limit and 64 planner calls per episode.
Object-level skills shorten the conversation but do not raise any of these limits.

\subsection{Validation, repair and archiving}
\label{sec:s3-validation}

A candidate becomes eligible for formal evaluation only after three checks.
The \emph{static guard} scans every source token and string literal of the package for forbidden access (simulator, private files, network, processes), checks the package layout and caps assets at 2\,MB.
The \emph{offline check} imports the package, builds the prompt and tool schemas, executes every tool example on copies of recorded observations of known cases and runs the lifecycle hooks; physical commands are collected by a stand-in executor and never sent to a robot, and base tools may be re-described but keep their argument schemas.
The \emph{live smoke} installs the package in one episode of a known case with 25 model requests and 1\,h, and records installation, normal termination, plugin errors and rule violations.
A failed check returns its report to the Engineer for repair, and the repaired package is checked again; optional trial episodes compare a candidate with its parent before submission but never replace the formal panel.
Table~\ref{tab:s3-ledger} gives the validation record of every submitted version.
A passing version is frozen, run by the three executors on the 100 refinement cases, and archived with its record.

\begin{table*}[tp]
\centering\scriptsize
\setlength{\tabcolsep}{4pt}
\caption{\textbf{Validation record of the five evaluated harness versions.} Code: lines of Python in the package. Prompt: system-prompt length in characters ($H_0$: 10,134). Offline: tasks whose recorded observations hosted the check and tool examples executed. Smoke: the live case, its end and the number of plugin errors. Every version passed all three checks before formal evaluation.}
\label{tab:s3-ledger}
\begin{tabular}{@{}l>{\raggedright\arraybackslash}p{0.33\textwidth}rrlrl@{}}
\toprule
Version & Plugin tools in the package (physical in \textbf{bold}) & Code & Prompt & Offline check & Examples & Live smoke (25 requests) \\
\midrule
$H_1$ & \textbf{cartesian\_servo} & 191 & 14,310 & tower, key, press & 3/3 & arrange 100008: model stop; 0 errors \\
$H_2$ & \textbf{cartesian\_servo}, remember\_episode & 299 & 15,892 & tower, key, press & 6/6 & tower 100005: request budget; 0 errors \\
$H_3$ & \textbf{cartesian\_servo}, \textbf{action\_sequence}, zoom\_image, view\_grid, remember\_episode & 437 & 16,667 & tower, key, press & 15/15 & classify 100002: request budget; 0 errors \\
$H_4$ & \textbf{cartesian\_servo}, \textbf{pick\_and\_lift}, vertical\_edge\_height, visual\_displacement, remember\_episode & 784 & 17,815 & tower, key, press & 15/15 & classify 100009: request budget; 0 errors \\
$H_5$ & scan, \textbf{pick}, \textbf{place}, \textbf{press}, \textbf{move}, \textbf{gripper}, \textbf{home}, remember & 1,794 & 18,779 & arrange, cover, classify & 24/24 & cover 100006: success in 16 requests; 0 errors \\
\bottomrule
\end{tabular}
\end{table*}

\section{Detailed Benchmark Results and Diagnostic Analyses}
\label{sec:s4}

All results in this section come from the 1,955 benchmark episodes of the five models (391 cases each) and aggregate to Tables~3 and~4 of the main paper.
The diagnostic analyses compare probe scores with task progress $P$ directly, not with the composite score, so cognition never appears on both sides.

\subsection{Correct judgments followed by failed execution}
\label{sec:s4-correct}

\paragraph{Selection rule.}
The unit is one model on one ID case (5 models $\times$ 120 cases $=$ 600 pairs).
For each pair we collect the eligible initial questions of basic perception, task understanding and planning.
A pair is selected if all three sets are non-empty and every question in them has a scored answer equal to 1; unanswered questions fail the rule.
Geometry, pointing, grasp/place and process probes are not part of the filter.
The outcome is the episode of the same case: success first, then zero or positive partial progress.

\begin{figure*}[tp]
\centering
\includegraphics[width=\textwidth]{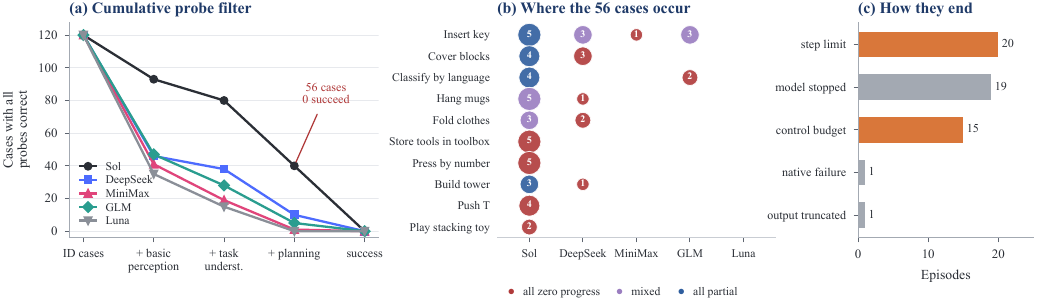}
\caption{\textbf{Correct semantic judgments do not ensure execution.} (a) ID cases per model whose basic-perception, task-understanding and planning answers are all correct, applying the three requirements cumulatively; none of the 56 remaining cases succeeds. (b) Tasks and models of the 56 cases; numbers count cases, colours give the outcomes. (c) End reasons of the 56 episodes.}
\label{fig:s4-correct}
\end{figure*}

\paragraph{Result.}
Exactly 56 pairs pass and none succeeds; 34 end with zero progress and 22 with partial progress (Fig.~\ref{fig:s4-correct}).
GPT-6.1 Sol contributes 40, DeepSeek 10, GLM 5, MiniMax 1 and GPT-6 Luna none; the filter is strict, and basic perception and planning each remove a large share of the cases of every model (Fig.~\ref{fig:s4-correct}a).
The 56 cases span ten tasks, from insertion and stacking to cloth folding, tool storage and button sequences, and they end mostly at a budget (35) or with the model stopping (19), not with a native failure (Fig.~\ref{fig:s4-correct}c).
On \emph{cover blocks} ID1, one of the 56 cases, GPT-6.1 Sol answers every semantic probe correctly and still stops at progress 30 (Fig.~\ref{fig:s2-case}).

\subsection{2D pointing versus grasp-usable 3D localization}
\label{sec:s4-spatial}

\begin{figure*}[tp]
\centering
\includegraphics[width=\textwidth]{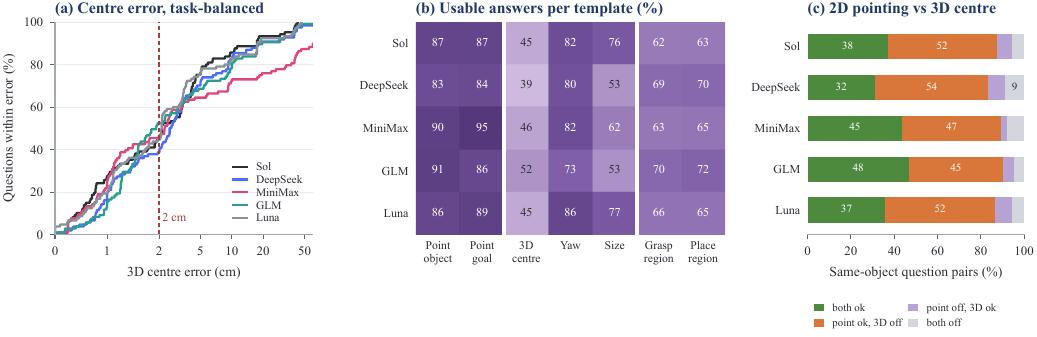}
\caption{\textbf{Image pointing is accurate; workspace localization is not.} (a) Task-balanced cumulative distribution of 3D centre error in ID (103 questions over 21 tasks per model; linear to 2\,cm, logarithmic beyond). (b) Usable answers per geometric template (task-macro); supports in tasks/questions: object pointing 21/103, goal pointing 11/55, centre 21/103, yaw 7/29, size 16/78, grasp 18/90, place 10/48. (c) Same-object pairs of object pointing and 3D centre; numbers count pairs.}
\label{fig:s4-spatial}
\end{figure*}

\paragraph{Statistics.}
The pointing score of the main paper is the task-macro 2D-pointing dimension (object and goal pointing).
The 3D statistic is narrower than the 3D-geometry dimension: it uses only object-centre questions and counts an answer within 2\,cm.
For each template we average the binary scores within a task and then over its applicable tasks; the centre statistic uses 103 questions over 21 tasks per model (Fig.~\ref{fig:s4-spatial}b gives every template's support in its caption).
This yields 44.8\% for GPT-6.1 Sol and GPT-6 Luna, 38.7\% for DeepSeek, 46.3\% for MiniMax and 52.4\% for GLM, against pointing scores of 85.1--91.9.

\paragraph{Error distribution.}
The cumulative error curves of Fig.~\ref{fig:s4-spatial}a weight each answer by $1/(T n_t)$, with $T=21$ tasks and $n_t$ centre questions in task $t$, so each curve crosses 2\,cm at the reported accuracy.
For GPT-6.1 Sol, DeepSeek and GPT-6 Luna, more than half of the misses lie between 2 and 5\,cm (51--57\%; 34\% for MiniMax and GLM), the range in which Fig.~\ref{fig:s2-calibration} shows closures rarely lifting the object.

\begin{figure*}[tp]
\centering
\includegraphics[width=\textwidth]{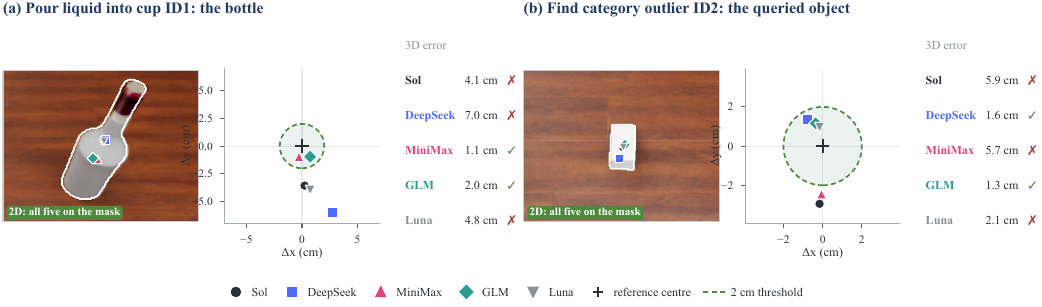}
\caption{\textbf{Right pixel, wrong place.} Two ID cases in which all five models point on the queried object (left, white contour: instance mask), while their 3D centre estimates (middle, horizontal offset from the reference) fall outside the 2\,cm threshold for three of five models. Right: full 3D error per model.}
\label{fig:s4-pointing}
\end{figure*}

\paragraph{Same-object pairs.}
Pairing each object-pointing answer with the centre answer for the same object isolates the gap (Fig.~\ref{fig:s4-spatial}c).
When GPT-6.1 Sol points on the object, its 3D centre is within 2\,cm in only 38 of 90 pairs (42\%); the rates for the other models are 37\% (DeepSeek), 49\% (MiniMax), 52\% (GLM) and 42\% (GPT-6 Luna).
In the two cases of Fig.~\ref{fig:s4-pointing}, all five models point on the bottle or the queried object, yet their 3D estimates scatter by up to 7\,cm.

\subsection{Which capabilities track progress}
\label{sec:s4-correlation}

\begin{figure}[tbp]
\centering
\includegraphics[width=\columnwidth]{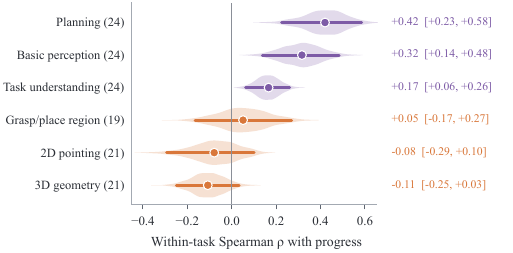}
\caption{\textbf{Semantic capabilities track progress within a task.} Pooled within-task Spearman $\rho$ between each ID capability and progress, with the 95\% task-bootstrap interval (bar) and the bootstrap distribution (shade). Numbers of tasks in parentheses.}
\label{fig:s4-correlation}
\end{figure}

To remove differences in task difficulty, we compare models within each task.
For capability $q$, we keep every task where all five models have a value of $q$, rank the five models on $q$ and on progress within the task (average ranks for ties), pool the model--task rank pairs and compute Spearman's $\rho$ over the pooled ranks.
The interval resamples whole tasks with replacement (2,000 draws, five models kept together) and takes the 2.5th and 97.5th percentiles.
Planning, basic perception and task understanding give $\rho=0.42$ [0.23, 0.58], 0.32 [0.14, 0.48] and 0.17 [0.06, 0.26]; grasp/place regions, pointing and 3D geometry give 0.05, $-0.08$ and $-0.11$, with intervals that include zero (Fig.~\ref{fig:s4-correlation}).
Process probes are excluded because they depend on reaching checkpoints and would correlate with progress by construction.

\subsection{Probe changes under distribution shift}
\label{sec:s4-shift}

For model $m$, metric $q$ and shift $s\in\{\mathrm{V},\mathrm{S},\mathrm{B}\}$ we compare each task with itself,
\begin{equation}
\overline\Delta^{q}_{m,s} = \frac{1}{|\mathcal T_{m,q}|}\sum_{t\in\mathcal T_{m,q}} \bigl(q_{m,t,s}-q_{m,t,\mathrm{ID}}\bigr),
\end{equation}
where $\mathcal T_{m,q}$ holds the tasks with a value in both conditions; matching is per task, not per layout.
We compare the six initial dimensions and progress, and not the composite VQA score, because ID adds process probes that the shifts do not have.

\begin{figure*}[tp]
\centering
\includegraphics[width=\textwidth]{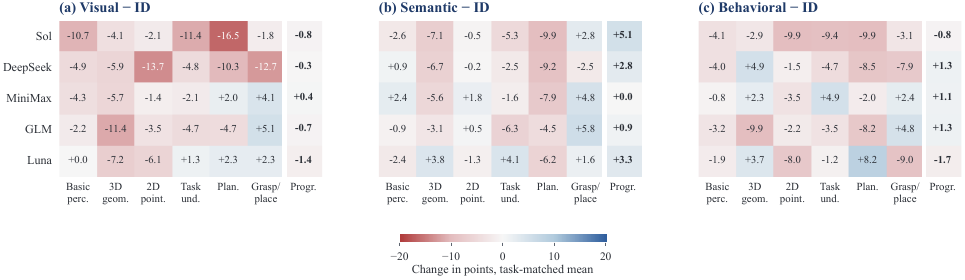}
\caption{\textbf{Probes move under shift while progress does not.} Shift-minus-ID change per model and metric, task-matched mean in points. Blue: higher under shift; red: lower. The last column of each panel is progress.}
\label{fig:s4-shifts}
\end{figure*}

Under visual shift (Fig.~\ref{fig:s4-shifts}a), GPT-6.1 Sol loses 16.5 points in planning, 10.7 in basic perception and 11.4 in task understanding while its progress changes by $-0.8$; DeepSeek loses 13.7 in pointing and 12.7 in grasp/place regions with a progress change of $-0.3$.
Across the five models, progress moves by at most 1.5 points, whereas individual capability scores move by up to 16.5.
The same pattern appears under the other shifts: semantic rewording lowers planning for every model (by 4.5 to 9.9 points) while progress is unchanged or higher (0.0 to $+5.1$), and behavioral changes lower planning for four models with progress within $\pm1.7$.

\paragraph{Summary.}
Visual shift has the broadest effect: it lowers 3D geometry and 2D pointing for all five models (by 4.1 to 11.4 and 1.4 to 13.7 points), and for GPT-6.1 Sol and DeepSeek it also lowers planning and task understanding.
Semantic rewording acts mainly on planning, which drops for every model, and leaves basic perception and pointing within 2.5 points.
Behavioral changes lower pointing for all five models and planning for four.
Progress hardly moves because it is bounded by execution rather than by these judgments: ID progress is already low (8.9 to 34.5), correct judgments alone do not complete tasks (\sref{sec:s4-correct}), and grasp-usable 3D localization is poor for every model (\sref{sec:s4-spatial}).
A weaker judgment therefore costs little additional progress, and only the probes reveal it.

\section{Harness Refinement and Transfer Results}
\label{sec:s5}

Every round produces one shared harness version that GPT-6.1 Sol, DeepSeek and MiniMax run unchanged; the main paper (Table~5) reports all three.
This section details the GPT-6.1 Sol runs: the refinement panel (\sref{sec:s5-setup}), every version (\sref{sec:s5-rounds}), the chain from diagnosis to revision (\sref{sec:s5-chain}), one paired case (\sref{sec:s5-case}), transfer (\sref{sec:s5-transfer}) and how the external baselines of main Table~6 are computed (\sref{sec:s5-external}).

\subsection{Refinement panel}
\label{sec:s5-setup}

The refinement panel has ten RoboDojo tasks with ten fixed layouts each: arrange largest number, build tower, classify by language, cover blocks, fold clothes, hang mugs, insert key, play stacking toy, press by number and store tools.
Every version is evaluated on the same 100 cases with the budgets of \sref{sec:s2-tools} and GPT-6.1 Sol at \emph{xhigh} effort; refinement episodes start directly with control and ask no probes.
Progress is 100 for success and the task's stage score otherwise (main paper, Sec.~3.4); every task has ten cases, so task and case means coincide.

\subsection{All versions}
\label{sec:s5-rounds}

\begin{figure*}[tp]
\centering
\includegraphics[width=\textwidth]{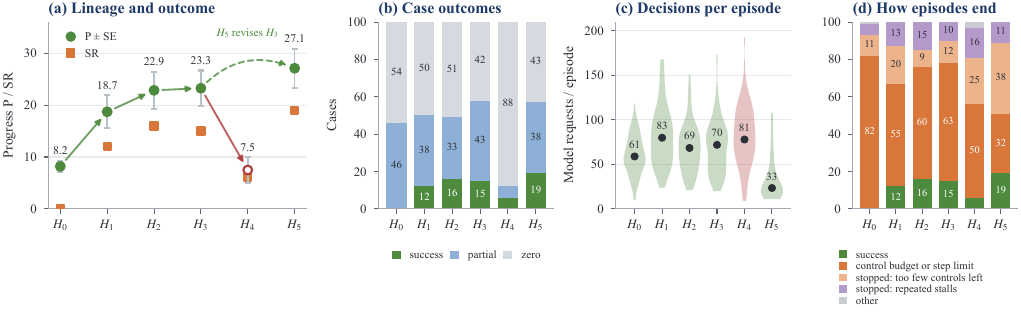}
\caption{\textbf{Six harness versions on the same 100 cases (GPT-6.1 Sol).} (a) Progress $\pm$ one standard error over cases and success rate; arrows follow the lineage of main Table~5, including the return from the $H_4$ regression to $H_3$. (b) Outcome of every case. (c) Model requests per episode (median dot, mean above). (d) End reasons; the executor may also stop itself when too few controls remain or after repeated stalls.}
\label{fig:s5-rounds}
\end{figure*}

Figure~\ref{fig:s5-rounds} summarises the six versions.
Progress rises from 8.2 ($H_0$) to 18.7, 22.9 and 23.3, drops to 7.5 with $H_4$, and reaches 27.1 with $H_5$; successes go from 0 to 12, 16, 15, 6 and 19.
Paired over the 100 cases, $H_1$ adds $10.5\pm2.7$ points to $H_0$, $H_2$ adds $4.2\pm2.5$ to $H_1$, and $H_5$ adds $18.9\pm3.2$ to $H_0$ and $3.8\pm1.9$ to its parent $H_3$.
Two shifts in how episodes run accompany the gains.
Under $H_0$, 82 of 100 episodes end at the control budget or the native step limit; under $H_5$, 32 do.
The mean number of model requests per episode is 61 under $H_0$, 69--83 under $H_1$--$H_4$ and 33 under $H_5$, where one skill call covers a whole pick or placement.
The largest gains occur on cover blocks, which goes from 21 to 100 with all ten layouts completed, on arrange largest number (21.5 to 71) and on classify by language (8 to 47).

\subsection{From diagnosis to revision}
\label{sec:s5-chain}

The baseline diagnosis agrees with the benchmark analysis of \sref{sec:s4}.
Over the 100 $H_0$ episodes, 82 have a root cause in the executor's own capability and 33 in the harness, with 4.5 causes per episode (Fig.~\ref{fig:s5-diagnosis}).
The most frequent root causes are spatial grounding (49), motion planning (47), placement (40), budget management (31) and grasp execution (31), while the ratings are highest for task understanding (2.84) and perception (2.40) and lowest for budget management (0.87) and placement (1.06).
The executor understands the tasks; it loses them in localization and in how it spends controls.
Table~\ref{tab:s5-chain} follows each version from the diagnosed evidence to the change, the evidence collected before submission, and the measured result.

\begin{table*}[tp]
\centering\scriptsize
\setlength{\tabcolsep}{3.5pt}
\renewcommand{\arraystretch}{1.12}
\caption{\textbf{Diagnosis-to-revision chain.} Evidence and checks are taken from each version's design note and validation record; results are the 100-case GPT-6.1 Sol panel, with the paired change relative to the parent.}
\label{tab:s5-chain}
\begin{tabular}{@{}>{\raggedright\arraybackslash}p{0.06\textwidth}>{\raggedright\arraybackslash}p{0.27\textwidth}>{\raggedright\arraybackslash}p{0.33\textwidth}>{\raggedright\arraybackslash}p{0.17\textwidth}>{\raggedright\arraybackslash}p{0.1\textwidth}@{}}
\toprule
Version & Diagnosed evidence & Change & Before submission & $P$ / SR ($\Delta P$) \\
\midrule
$H_1$ \newline {\tiny from $H_0$} & 82/100 episodes end at the control budget or the native step limit; in arrange layout 100000, routine descents and lifts cost 23 controls each while late fine moves cover similar distances in 5; returns and wrist flips waste controls. & Bounded servo (\code{cartesian\_servo}) toward one executor-selected pose from the measured controlled frame, stopping on convergence, stall, rejection, uncertainty or a 20-command ceiling, without gripper changes; a state card with measured poses, home references and remaining controls. & No plugin problems in 37 live trial episodes. & 18.7 / 12 \newline (+10.5) \\
$H_2$ \newline {\tiny from $H_1$} & After context compaction the executor re-reads notes that still say ``No observations yet'' although it has grounded and moved objects; verified grasp settings and plans do not accumulate. & Persistent episode memory: bounded ledgers of commands, measured outcomes and geometry; an executor-authored checkpoint (\code{remember\_episode}, or attached to a servo call) injected into every request; intent kept apart from observation. & 50 matched trial cases: +4.3 $\pm$ 3.4 over $H_1$; no plugin problems. & 22.9 / 16 \newline (+4.2) \\
$H_3$ \newline {\tiny from $H_2$} & Repetitive down/up, lift/release and reset motions are serialised as one physical call per request; press can take 85 requests with the card counts read correctly. & Action batching (\code{action\_sequence}: 1--24 executor-specified commands forwarded unchanged, stopping on rejection or uncertain state); \code{zoom\_image} and \code{view\_grid} re-render the latest RGB at an executor-chosen pixel. & Trial batches and full-episode probes without plugin failures; batching used in press and classification. & 23.3 / 15 \newline (+0.4) \\
$H_4$ \newline {\tiny from $H_3$} & False grasp retention: closed but empty jaws are taken as holding, TCP and jaw contact are confused, and repeated retries exhaust the control budget. & Projected TCP and finger positions overlaid on the head image; a \code{pick\_and\_lift} macro on an executor-given grasp pose that never claims retention; raised-height and fixed-camera displacement tools; long local-servo transports routed back to planned reaches. & Static and offline checks with 15 tool examples; tools exercised in trial episodes. & 7.5 / 6 \newline ($-$15.8) \\
$H_5$ \newline {\tiny from $H_3$} & Step-wise metric control from RGB remains the bottleneck: under $H_4$, 50 of the 94 failed episodes end at the control budget or step limit and 25 more stop with too few controls. The archived traces show a recurring false grasp: 32\% of gripper closures lift nothing while the executor carries on as if holding, and one pick takes about ten model decisions. & Object-level skills: \code{scan} numbers table objects; \code{pick} localises the named target from head and wrist views, descends, closes, lifts and reports \emph{holding} or \emph{empty} from finger joints (sum above 5\,mm after the lift); \code{place}, \code{press}, \code{move}, \code{gripper}, \code{home}. The executor still chooses every object, destination, arm and order. & Holding/empty rule checked against archived grasps with known lift outcomes (746 true and 12 false positives); offline check on three tasks; live smoke succeeds. & 27.1 / 19 \newline (+3.8) \\
\bottomrule
\end{tabular}
\end{table*}

\paragraph{The return from $H_4$ to $H_3$.}
$H_4$ is the only version that lowers progress (Fig.~\ref{fig:s5-rounds}a).
With long transports routed back to planned reaches, the executor again runs out of controls: of the 94 failed $H_4$ episodes, 50 end at the control budget or the step limit and 25 more stop because too few controls remain (Fig.~\ref{fig:s5-rounds}d).
The archive keeps $H_4$ with its diagnosis, and the evaluator revises $H_3$ rather than $H_4$.
$H_5$ addresses the two weaknesses identified in \sref{sec:s4}, 3D localization and tracking of the physical state, by moving metric control into skills that report what physically happened.

\begin{figure*}[tp]
\centering
\includegraphics[width=\textwidth]{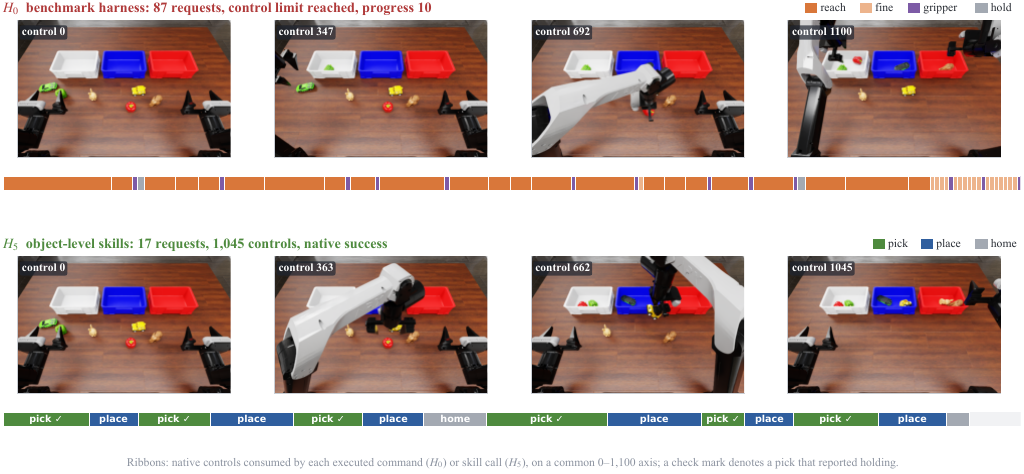}
\caption{\textbf{Classification layout 100005 under $H_0$ and $H_5$.} Head-camera frames at similar control counts (unaltered RGB), with ribbons showing how each episode spends its 1,100 native controls. Under $H_0$ the executor makes 87 requests of short reach, fine and gripper moves and reaches the control limit with progress 10. Under $H_5$ it issues 17 requests; six picks, each reporting \emph{holding}, and six placements sort all objects, and the environment reports success after 1,045 controls.}
\label{fig:s5-case}
\end{figure*}

\subsection{One case under $H_0$ and $H_5$}
\label{sec:s5-case}

Figure~\ref{fig:s5-case} shows what the change of interface means for one episode.
Under $H_0$, the executor spends its controls on many short reach and fine commands and has completed one category (progress 10) when the limit arrives.
Under $H_5$ its 17 requests are one start, one scan, one memory note, six picks, six placements and two homing calls.
The first pick names the green pepper with the left arm, executes nine shared-executor commands using 93 controls, and reports \emph{holding} with a 46.6\,mm finger gap; the following placement uses 53 controls.
The executor's object-to-basket assignment and the list of remaining objects persist in its memory across calls, and every object and destination is its own choice.

\subsection{Transfer to tasks excluded from refinement}
\label{sec:s5-transfer}

\begin{figure}[tbp]
\centering
\includegraphics[width=\columnwidth]{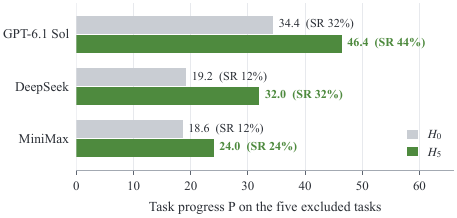}
\caption{\textbf{The frozen $H_5$ transfers to tasks excluded from refinement.} Progress and success rate of the three executors on the 25 transfer cases, as in main Table~5.}
\label{fig:s5-heldout}
\end{figure}

The transfer panel contains the five ID cases of push T, solve equation, stack bowls, place between references and clear keyboard then close laptop; none of these tasks is run during refinement.
The frozen $H_5$ runs each case once with unchanged budgets.
For GPT-6.1 Sol, progress rises from 34.4 to 46.4 and successes from 8 to 11 of 25 (Fig.~\ref{fig:s5-heldout}); task and case weights coincide because every task has five cases.
DeepSeek and MiniMax rise from 19.2 to 32.0 and from 18.6 to 24.0 in progress, and from 12\% to 32\% and 24\% in SR.

\subsection{External baselines}
\label{sec:s5-external}

The external rows of main Table~6 average the official RoboDojo-Sim leaderboard (cited in the main paper) over the ten refinement tasks.
For a policy $m$,
\begin{equation}
\begin{aligned}
P^{\mathrm{ext}}_m &= \tfrac{1}{10}\textstyle\sum_{t} P^{\mathrm{official}}_{m,t},\\
\mathrm{SR}^{\mathrm{ext}}_m &= \tfrac{1}{10}\textstyle\sum_{t} \mathrm{SR}^{\mathrm{official}}_{m,t},
\end{aligned}
\end{equation}
rounded once to one decimal; for example GPT-6 Astra gives 35.86 and 28.80, shown as 35.9 and 28.8.
The DeepSeek-V4.1 Flash row is the leaderboard's own entry, separate from our executions.

\let\input\arxivOriginalInput
\FloatBarrier

\end{document}